Full Length Article

# Physics-informed unit-normalized selective embedding with harmonic loss for fault identification using vibration and acoustic signals

Mert Sehri

*University of Ottawa, Department of Mechanical Engineering, Ottawa, ON K1N 6N5, Canada*

ABSTRACT

Induction motors generate vibration and acoustic signals from mechanical imbalance, electromagnetic forces, and structural transmission through the machine housing. Interpreting harmonic fault signatures from these responses becomes difficult when different types of sensors are used due to bandwidth and signal scaling limitations. This work investigates how physics-informed signal representation can improve fault diagnosis using both industrial sensors and cell phone sensors. A unit-consistent normalization approach is introduced to allow comparison between vibration acceleration and acoustic pressure signals by converting both signals into equivalent vibration velocity representations. Based on this formulation, a structured signal processing framework named Unit-Normalized Selective Embedding with Harmonic Loss (UNSE-HL) is proposed, combining unit normalization, selective embedding, and a physics-informed harmonic loss function to improve the representation of modulation patterns during diagnosis. Experiments are conducted using the induction motor datasets collected under multiple operating conditions with both structurally mounted sensors and cell phones. Envelope spectral analysis shows that rotor harmonics are observable across cell phone sensors after normalization; this observability does not by itself establish classification reliability, which is evaluated separately. Time-frequency representations combined with the proposed embedding strategy improve diagnosis accuracy and classification stability relative to conventional signal representation approaches on the datasets and devices evaluated in this study. These findings highlight the importance of signal transmission physics in condition monitoring and indicate that, for the specific smartphone sensors and operating conditions tested here, appropriate preprocessing improves the usability of low-bandwidth sensors for fault diagnosis.

## 1. Introduction

Rotating electrical machines generate structured vibration and acoustic signatures caused by mechanical imbalance, electromagnetic excitation, rotor and stator interaction, and defects induced by motor modulation [1–4]. These responses propagate through structural transmission paths and airborne pathways, allowing signals to be collected that reflect the coupled electromechanical behaviour of the system. The interaction between excitation forces, structural resonances, and transmission conditions results in amplitude and frequency modulation phenomena that are widely exploited for condition monitoring and fault diagnosis of rotating

*E-mail address:* msehr006@uottawa.ca.

machinery [5].

Vibration diagnosis has therefore become a widely used tool for machinery health assessment due to its sensitivity to localized defects and transient impact responses. Classical signal processing approaches such as envelope analysis, spectral kurtosis, and time–frequency decomposition have been used to improve the detectability of fault harmonics under noisy industrial conditions [6–8]. Works in modulation analysis and bearing diagnosis have shown that impulsive forces excite structural resonances, producing characteristic spectral sidebands and envelope signatures that can be interpreted to identify fault severity and location [9–11]. More recent research has included adaptive demodulation techniques and resonance band selection strategies to improve robustness under variable speed and non-stationary operating conditions [12–14].

In addition to structural vibration measurements, airborne acoustic sensors have been explored as an alternative for monitoring rotating electrical machines [15]. Acoustic radiation arises from electromagnetic force ripple, structural vibration coupling, and aerodynamic interactions within the machine enclosure. Studies have shown that sound pressure signals can contain diagnostically relevant harmonic content associated with rotor slot passing frequencies, electrical supply harmonics, and mechanical excitation [16–18]. Acoustic sensors can be important in applications where direct mounting of vibration sensors is difficult or where remote monitoring is required. However, analyzing acoustic signals is challenging due to environmental noise contamination and attenuation effects.

Recent advances in multi-sensor signal analysis have focused on combining vibration and acoustic signals to enhance diagnostic reliability. Signal fusion strategies have shown that improved signal-to-noise ratio and increased sensitivity to weak fault signatures achieved by transmission pathways and excitation observability make fault identification easier [19,20]. Despite these advances, many fusion and data diagnosis frameworks treat measured signals as numerical inputs rather than as physical dynamic processes [21,22]. As a result, preprocessing procedures such as scaling, normalization, and segmentation are applied without consideration of measurement units, excitation scaling behaviour, or transmission attenuation characteristics [23–25].

This gap in research becomes important when integrating signal processing methodologies with modern machine learning approaches for fault diagnosis. While machine learning models obtained high classification performance using spectrogram representations and deep neural architectures, the physical consistency of signal representations used for training is ignored. Variations in sensor sensitivity, mounting conditions, and measurement bandwidth can alter the observable harmonic structure of vibration and acoustic signals, potentially reducing the interpretability and generalization capability of learned models. Furthermore, low-cost integrated sensors such as mobile devices introduce additional limitations related to sampling frequency, raising questions about their ability to capture meaningful modulation effects [26–28].

Another research gap includes the lack of structured frameworks that connect signal analysis based on physics with data loading methods for machine learning diagnosis. Conventional segmentation or embedding techniques are driven by statistical or computational considerations rather than by the dynamic characteristics of rotating machinery signals. From a physical perspective, preserving amplitude proportionality and modulation during preprocessing is important for diagnosis so that the underlying excitation mechanisms remain unchanged.

To address these challenges, this work proposes a physics-informed signal representation and connects it to machine learning framework that accounts for the physical scaling and origin of signals. A physics based selective embedding formulation called Unit-Normalized Selective Embedding with Harmonic Loss (UNSE-HL) is introduced. The proposed approach combines signal normalization with structured temporal embedding to ensure that amplitude relationships associated with excitation forces, structural transmission, and acoustic radiation are preserved during the learning process. The primary contribution of this work is a physics-informed harmonic loss function that constrains learned representations to align with known fault harmonic frequencies, allowing physically consistent feature learning across different sensors and datasets. Unlike conventional embedding strategies that focus on maximizing data diversity, UNSE-HL is designed to maintain modulation harmonic characteristics while reducing variability caused by sensor scaling effects.

By embedding signals that are first normalized with respect to their physical characteristics, the proposed framework allows machine learning algorithms to operate on representations that include the original multi signal data without the loss of features. This creates a physically meaningful vibration and acoustic signal analysis framework and applies it to modern data diagnosis.

The main contributions of this paper are summarized as follows;

- A physics-informed signal processing framework called UNSE-HL is proposed, combining unit-consistent normalization, structured embedding, and a physics-informed harmonic loss function for multi-sensor fault diagnosis.
- A comparison of vibration and acoustic transmission analysis is conducted to evaluate how sensors influences harmonic fault signature observability.
- A framework is developed that connects machinery signal processing theory with machine learning data representation strategies.
- Experimental validation on the datasets, devices, and baselines evaluated in this study demonstrates that physics-consistent embedding improves interpretability and classification stability for fault identification.

The remainder of this paper is organized as follows. Section 2 presents the theoretical background describing excitation mechanisms, modulation behaviour, and signal transmission pathways in rotating electrical machines. Section 3 introduces the proposed unit normalization formulation and UNSE-HL embedding strategy and describes the experimental setup and signal processing procedures. Section 4 presents the comparative vibration-acoustic analysis and evaluates the proposed method to existing diagnosis methodology. Section 5 includes the potential applications of the proposed method and limitations, and Section 6 concludes the paper.

## 2. Theory

### 2.1. Induction motor excitation

Induction motors have multiple excitation sources due to their complex design. Typically, these excitations originate from mechanical, and electromagnetic reasons. Mechanical excitation is typically caused by rotor imbalance, shaft misalignment, and bearing defects. These excitations produce impulses that create structural resonances within the motor [29]. As for electromagnetic excitation, it arises from magnetic flux variation, eccentricity, and supply frequency harmonics which results in force ripple acting on rotor components [30]. These excitations produce responses that are reflected in the amplitude, frequency modulation, and nonlinear coupling behaviour.

The vibration response in the machine housing can be interpreted as the convolution between excitation forces and the structural transfer function of the system [31]. This relationship is expressed as

$$x(t) = h(t)*f(t) \tag{1}$$

where $f(t)$ represents excitation forces and $h(t)$ denotes the impulse response of the mechanical structure, and the operator $*$ denotes convolution. Resonance amplification occurs in the frequency domain when excitation frequencies collide with structural natural frequencies, resulting in increased defect harmonics.

### 2.2. Modulation behaviour and fault signature formation

Rotating machinery generates defects in the form of repetitive impacts that excite high-frequency resonances. These resonances are modulated by shaft rotational frequency and load variation, producing characteristic sideband structures in the vibration spectrum. For bearings modulation is caused by periodic variation in contact stiffness and impact spacing which leads to defect characteristic frequencies [32]. Similarly, electromagnetic excitation produces harmonics around electrical supply frequency and rotor slot passing frequency. Amplitude modulation of a resonance can be represented as

$$x(t) = [1 + m(t)]c(t) \tag{2}$$

where $c(t)$ is the resonance carrier and $m(t)$ represents the modulation function that is relevant to the fault dynamics. Envelope analysis, a demodulation technique that is used to identify fault information contained in $m(t)$.

### 2.3. Structural and airborne transmission

Excitation forces propagate through the machine structure as a mechanical transmission path before being measured as vibration signals or radiated as airborne acoustic pressure[33]. Structural transmission depends on mounting stiffness, damping distribution, and boundary conditions, whereas acoustic radiation is dependent on surface vibration velocity and enclosure geometry [33]. The same excitation source may produce different spectral representations in vibration and sound measurements due to the previously explained phenomena. Understanding transmission behaviour is essential when comparing sensors or when combining multi-sensor information for diagnosis.

The difference between near-field and far-field acoustic radiation is central to relating collected sound pressure to source vibration velocity. In the geometric near field, at distances comparable to or smaller than the acoustic wavelength, the sound field contains a reactive component that does not propagate energy away from the source, and the simple relationship between pressure and particle velocity assumed for plane or spherical waves does not hold. In the far field, at distances large relative to both the source dimensions and the acoustic wavelength, the field approximates outward-propagating waves for which pressure and particle velocity are related by a fixed, real acoustic impedance. The applicability of this fixed-impedance relation is governed by the acoustic wavenumber-distance product $kr = 2\pi \mathrm{rf/c}$, where r is the microphone standoff distance and f is the frequency of interest, rather than by the distance-to-wavelength ratio alone. For the standoff distances used in this study (0.1–0.3 m), $kr$ exceeds unity, the conventional far-field threshold, only above approximately 180–550 Hz. The shaft rotational frequencies analyzed in this work (15–60 Hz) and their first several harmonics therefore fall within the geometric near field, where a reactive pressure component is present and the fixed-impedance relation of Eq. (6) is not rigorously valid. Consistent with this, Eq. (6) is treated in this work as an approximate unit-conversion proxy rather than a validated recovery of acoustic particle velocity (Section 3.2).

### 2.4. Influence of sensor bandwidth and measurement scaling

The modulation harmonics depend on sensor bandwidth and dynamic range. High-frequency resonance excitation associated with defects may be attenuated when sampling frequency is limited. Furthermore, vibration acceleration, velocity, and acoustic pressure are measured in different physical units, leading to amplitude scaling differences that distort relative harmonic energy distribution if signals are directly combined or normalized using statistical methods [34]. From a physical perspective, consistent signal interpretation requires unit-aware normalization that preserves proportional relationships between excitation forces and measured responses. Without such consistency, machine learning algorithms interpret sensor scaling as diagnostic features, reducing generalization capability. Integration of acceleration to velocity introduces sensitivity to low-frequency signals. Signal conditioning prior to integration is therefore a physically motivated preprocessing requirement, not a computational convenience, since uncorrected drift energy concentrates in the low-frequency bands that overlap with shaft rotational harmonics relevant to fault diagnosis.

### *2.5. Physics-Informed signal representation and embedding*

To address these challenges, this work introduces a physics-informed signal representation strategy named UNSE-HL. The proposed concept is based on three principles;

- Unit conversion, where sensor signals are transformed into representations that maintain physical amplitude proportionality across sensors.
- Selective embedding [35] focuses on signal segments which are structured during data presentation to emphasize modulation diversity while preserving harmonic content.
- Harmonic loss guides the learning process toward physically meaningful frequency locations by penalizing feature activations that do not align with known fault harmonic frequencies.

From a signal processing viewpoint, UNSE-HL uses structured sampling applied to a physically normalized signal space. This formulation improves the diagnosis capability and the ability of learning algorithms to capture excitation dynamic.

## 3. Methodology

### *3.1. Selected datasets*

Two experimental datasets are selected for analysis, the first dataset uses industry-grade sensors (i.e. PCB, model 603C01, PCB, model 623C01, and PCB, model 130F20) and is called the University of Ottawa Electric Motor Dataset (UOEMD) [36] while the second dataset consists of mobile devices (i.e. Samsung Galaxy A50, Samsung Galaxy S6, and iPhone 13) and is called the Induction Motor Vibration and Acoustic Cellular Device (IM-VACD) [37]. Both datasets use an accelerometer and a microphone and have the same sampling frequency at 42 kHz for acoustic data while accelerometer sensors differ due to cell phone accelerometer limitations. Industry grade accelerometer sensor has a sampling rate of 42 kHz while cell phone dataset sampling frequency is dependent on the phone being tested. For instance, iPhone 13 had 100 Hz, Samsung Galaxy S6 is collected at 200 Hz, and Samsung Galaxy A50 is collected at 490 Hz. These accelerometer sampling rates are fixed by the operating system and hardware of each consumer device rather than independently selectable, reflecting realistic deployment conditions for smartphone condition monitoring rather than a constraint imposed by the experimental design. The resulting Nyquist frequencies (50 Hz, 100 Hz, and 245 Hz for the iPhone 13, Samsung Galaxy S6, and Samsung Galaxy A50 respectively) directly determine the number of shaft harmonics observable for each device at the operating speeds studied, and the correspondingly limited harmonic SNR for these devices, both quantified in Section 4.1. All the dataset consists of 10-second recordings. These devices are positioned near operating induction motor under controlled fault conditions. Both dataset are collected using a rigid mounting configuration allowing the closest mechanical transmission to the device housing and consist of data collected using a non-contact configuration in which acoustic radiation is measured through airborne transmission. The test rig set up is depicted in Fig. 1.

Each dataset consists of time-series recordings corresponding to multiple machine operating states including healthy operation and fault conditions. The datasets therefore represent practical sensor constraints associated with low-bandwidth monitoring systems.

To allow nonbiased comparison of the datasets, signals are segmented into fixed windows. Conventional preprocessing steps such as band filtering are applied only to remove signal relevant bias. No statistical normalization or feature engineering procedures are applied prior to the proposed unit normalization to preserve physical signal characteristics.

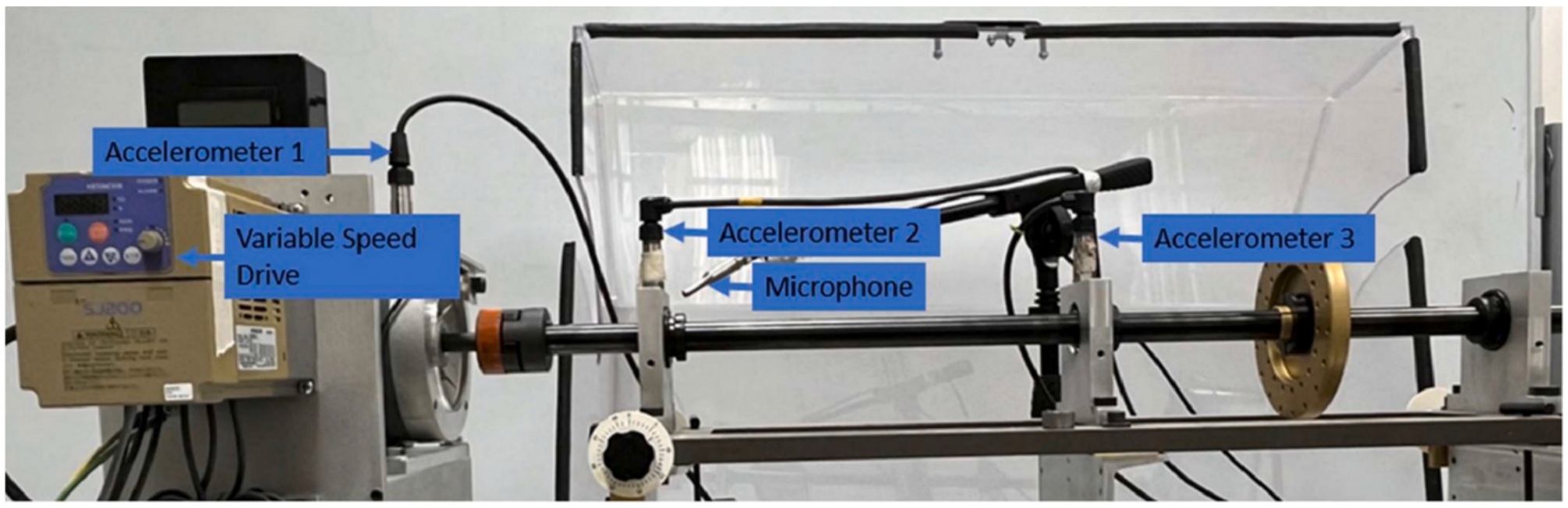

**Fig. 1.** Experimental setup of the induction motor test rig [38].

## 4. Algorithm 1. UNSE-HL signal processing procedure

Given: raw accelerometer signal a(t), raw acoustic signal p(t), sampling rates $f_a$, $f_p$, shaft frequency .$f_s$

**Filtering.** Apply zero-phase Butterworth high-pass filter (fc = 2 Hz) to a(t), yielding $a_{hp}$(t) (Eq. (4))

**Integration.** Integrate $a_{hp}$(t) to obtain vibration velocity $v_a$ (t) (Eq. (5))

**Acoustic conversion.** Convert p(t) to velocity-equivalent $v_p$ (t) via fixed impedance scalar ρc (Eq. (6))

**Segmentation.** Segment $v_a$(t) and $v_p$ (t) into 4-second windows with 50% overlap (2-second hop)

**Signal representation** *(condition-dependent, see Section 3.6)*:

- **Conditions A/B**: segment retained at native sample rate → STFT (Step 7) → spectrogram resized to 64 × 64 (image-domain resizing, not time-domain resampling)
- **Conditions C/D**: segment resampled to 512 samples in the time domain via naive linear interpolation (see Table 6 for comparison against anti-aliased polyphase resampling), then alternately embedded across M = 4 intervals per UNSE (Section 3.3)

**STFT.** Compute short-time Fourier transform (nperseg = 128, noverlap = 64)

**Harmonic mask construction** *(Condition D only)*: build harmonic attention mask m(ω) from f_s using Eq. (9)

**Model training.** Train ResNet-8 using $\mathscr{L}_{total} = \mathscr{L}_{CE} + \lambda_h \cdot \mathscr{L}_{harmonic} + \lambda_s \cdot \mathscr{L}_{sparse}$ (Condition D) or $\mathscr{L}_{CE}$ alone (Conditions A-C)

Output: trained classifier, per-condition test accuracy.

### 4.1. Physics unit normalization

Three related but distinct operations are relevant to this study include unit conversion, which transforms a signal’s physical units without altering its relative amplitude structure (e.g., acceleration to velocity via integration, or pressure to a velocity-equivalent proxy via a fixed impedance scalar); statistical normalization, which rescales a signal’s amplitude distribution using data-derived statistics (e.g., z-score, min–max); and amplitude matching, which rescales one channel's amplitude to match another’s absolute level. This study applies only unit conversion, as detailed below. No statistical normalization or amplitude matching is applied at any stage of the procedure (Table 9), and the term ‘unit normalization’ used throughout this manuscript refers specifically to the unit conversion procedure defined by Eqs. (3)–(6).

A key limitation when combining vibration and acoustic signals includes the difference in physical units. Accelerometers typically measure acceleration $a(t)$ in $\mathrm{m/s^2}$, whereas microphones measure acoustic pressure $p(t)$ in Pa. Direct comparison or fusion of such signals distort the harmonic energy distribution. To address this issue, both signals are transformed into an equivalent vibration velocity representation. For structural vibration measurements, velocity is obtained through time-domain integration represented by

$$v_a(t) = \int a(t)\,dt \tag{3}$$

where $v_a(t)$ represents vibration velocity derived from acceleration. Direct time-domain integration of acceleration signals is susceptible to drift caused by DC offset and low-frequency measurement noise, which accumulates during integration and distorts the velocity waveform baseline. To prevent this, a high-pass filter is applied to the acceleration signal prior to integration. The filtered acceleration is defined as

$$a_{hp}(t) = a(t) - a_{lp}(t) \tag{4}$$

where $a_{lp}(t)$ represents the low-frequency content removed by a zero-phase Butterworth high-pass filter with a cutoff frequency of $f_c =$ 2 Hz, selected to eliminate DC drift and sub-rotational frequency noise while preserving all fault harmonic content above the shaft rotational frequency. The drift-corrected vibration velocity is then obtained as

$$v_a(t) = \int a_{hp}(t)dt \tag{5}$$

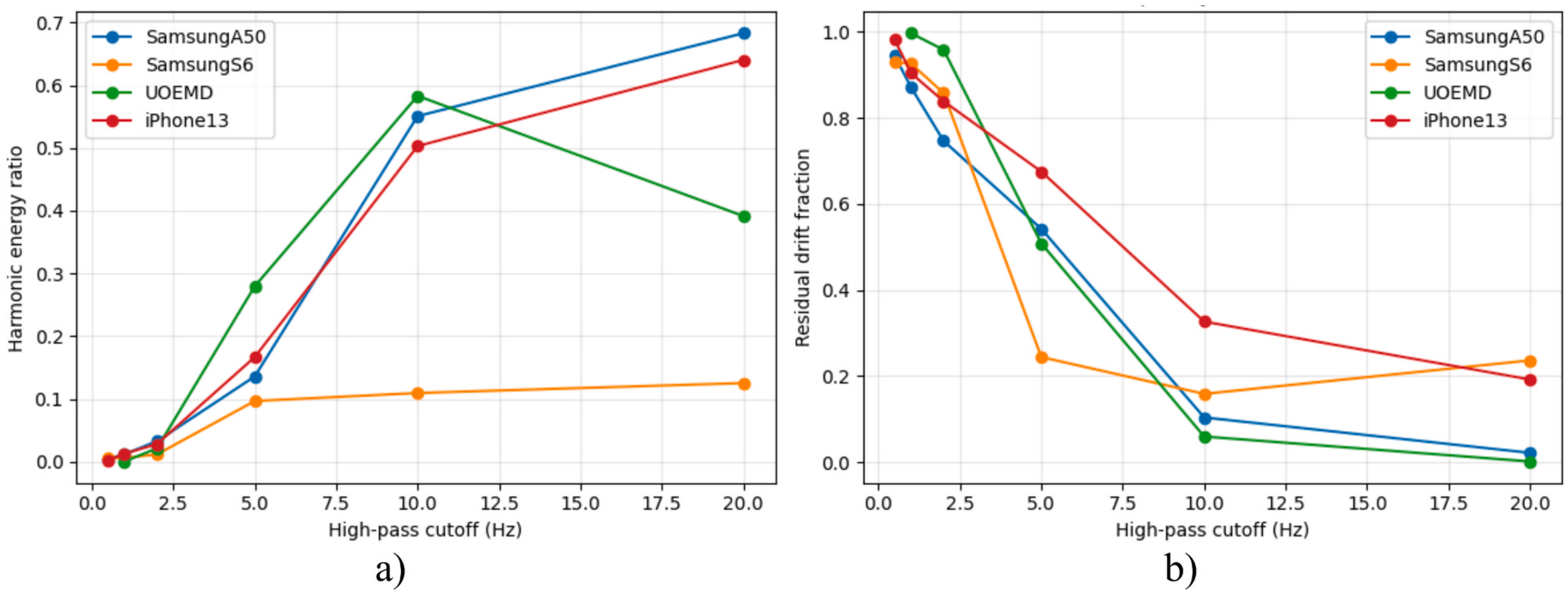

**Fig. 2.** High-pass cutoff sensitivity analysis for one representative rotor-unbalance recording per sensor at 15 Hz shaft speed. a) Harmonic energy ratio quantifies the fraction of envelope-spectrum energy concentrated within 1 Hz of the shaft frequency and its first five harmonics; b) residual drift fraction quantifies the fraction of envelope-spectrum energy remaining below half the shaft frequency. Harmonic ratio increases at higher cutoffs partly because the shaft fundamental itself is attenuated as the cutoff approaches shaft speed, concentrating remaining energy in higher-order harmonics; this is not evidence that higher cutoffs improve fault observability.

This preprocessing step ensures that integration does not introduce artificial low-frequency energy into the velocity representation that could corrupt the harmonic energy distribution used in the subsequent analysis. The 2 Hz cutoff is selected conservatively relative to two constraints since it lies well below the lowest shaft rotational frequency present in the datasets (15 Hz), and below the lowest sub-harmonic frequency location targeted by the harmonic loss function (Section 3.4), corresponding to 0.4 times the shaft frequency, or 6 Hz at the lowest tested speed. A sensitivity analysis varying the cutoff from 1 to 20 Hz across all four sensor types is shown in Fig. 2. The plot confirms that higher cutoffs increase the fraction of envelope-spectrum energy concentrated at shaft harmonics, but this trend partly reflects attenuation of the fundamental shaft harmonic itself as the cutoff approaches shaft speed, rather than improved fault observability. The 2 Hz cutoff avoids this failure mode across the full range of shaft speeds and harmonic loss target frequencies used in this study, at the cost of retaining more low-frequency drift energy than a higher cutoff would.

For acoustic signals, the equivalent velocity representation is obtained from sound pressure using the plane-wave acoustic impedance relation

$$v_p(t) = \frac{p(t)}{\rho c} \tag{6}$$

where $\rho$ denotes air density and $c$ represents the speed of sound. As established in Section 2.3, the shaft rotational frequencies and their lower-order harmonics analyzed in this work fall within the geometric near field for the microphone standoff distances used (0.1–0.3 m), where the fixed-impedance relation of Eq. (6) is not rigorously valid. Only content above approximately 180–550 Hz satisfies the far-field criterion $kr > 1$. Furthermore, the objective of Eq. (6) is not to recover absolute particle velocity with physical precision, but to produce a unit-consistent proxy that places acoustic pressure on the same dimensional scale as vibration velocity for normalization purposes. The scalar ρc is a fixed physical constant that preserves the harmonic structure of p(t) under this transformation. Both $v_a(t)$ and $v_p(t)$ are therefore expressed in consistent velocity-equivalent units (m/s) without further amplitude rescaling, allowing direct comparison of harmonic content between sensors while preserving each channel's true relative amplitude. Fig. 3 presents the resulting envelope spectra for both channels, where the accelerometer and acoustic representations retain distinct amplitude distributions attributable to real transmission attenuation rather than arbitrary sensor calibration, consistent with the physical transmission behaviour described in Section 2.3. Because no amplitude-matching normalization is applied between channels, the scalar $\rho c$ in Eq. (6) remains an active scaling factor throughout the pipeline rather than one that cancels; it is fixed by air density and the speed of sound and therefore does not distort the relative harmonic structure of $p(t)$, but it does determine the absolute amplitude of the acoustic velocity-equivalent representation relative to the accelerometer channel.

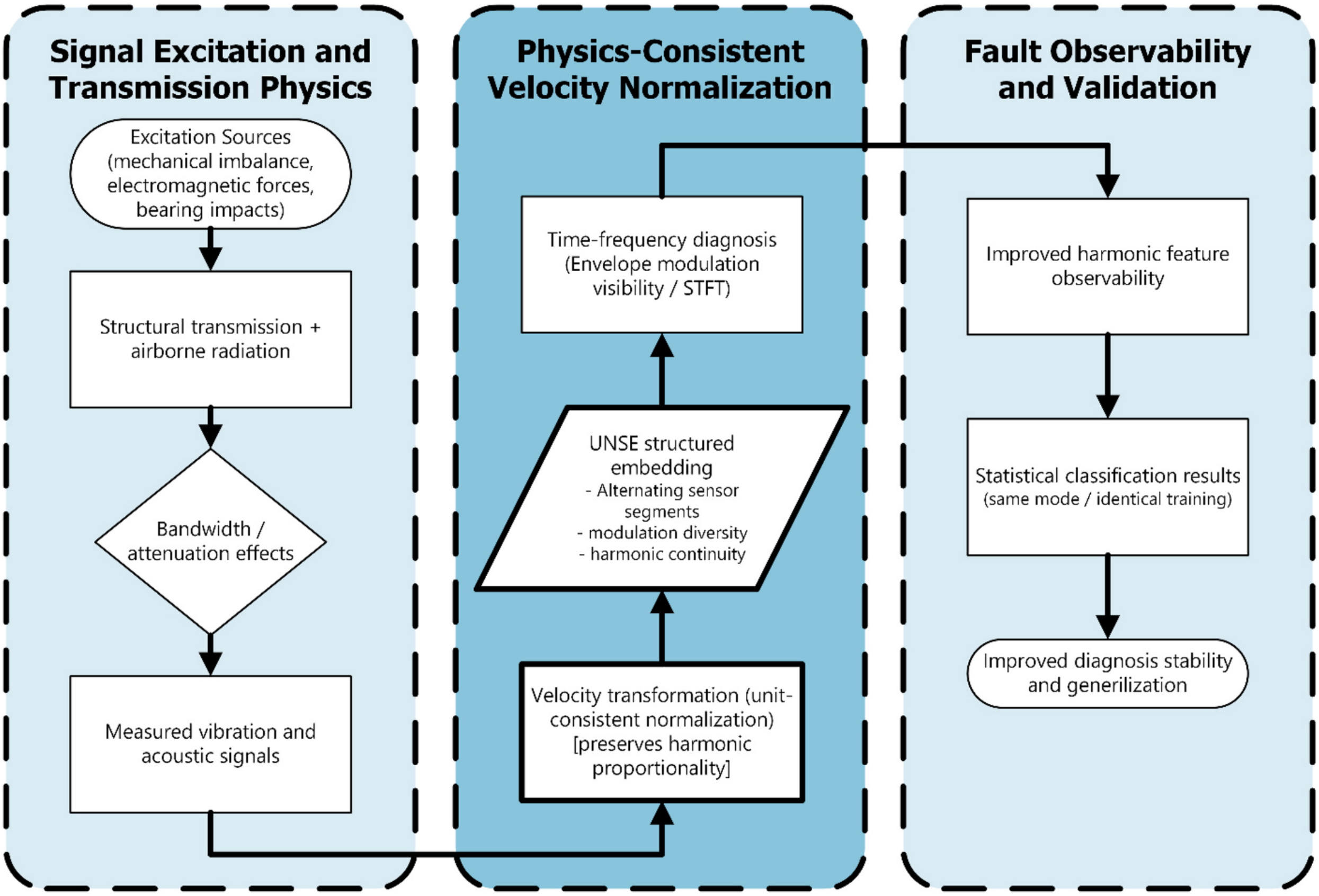

**Fig. 3.** Physics-consistent signal representation framework for harmonic fault observability and diagnostic validation.

### *4.2. Proposed UNSE method*

After unit normalization, signals are organized using the proposed UNSE method. Unlike conventional segmentation approaches that sequentially feed windows into learning models, UNSE constructs signals by alternating which sensor supplies each of a fixed number of consecutive time intervals, formalized below. The embedding increases information diversity within each training sample while maintaining physically normalized signal amplitudes. From a signal processing perspective, UNSE can be interpreted as a structured sampling mechanism that improves modulations associated with different excitation sources. The approach makes generalization of machine learning models easier by focusing on harmonic structures rather than single sensor amplitude variations.

## 5. Setup and definitions

Let $d$ be a fixed recording of duration $T$, corresponding to one physical trial (fixed machine health state, operating speed). Because the accelerometer and microphone acquire simultaneously (Section 3.1), the unit-converted velocity-equivalent signals $v_a(t)$ and $v_p(t)$ (Eqs. (3)–(6)) are both defined over the same common time axis $t \in [0, T)$.

Let $\mathrm{M} = 4$ and partition the embedded sample’s duration $T_{total}$ into M consecutive, non-overlapping intervals $I_1, \cdots, I_M$ of equal length $L = T_{total}/M$, where $I_k = [(k-1)L, kL)$. Define the alternation map $\sigma(k) = a$ if $k$ is odd, $\sigma(k) = p$ if $k$ is even. The embedded signal is shown in Eq. (7).

$$x_t = v_\sigma(k)(t), for t \in I_k, k = 1, \cdots, M. \tag{7}$$

By construction, $x$ is defined once for every $t \in [0, T_{total})$; no sample is duplicated or skipped, and x’s time axis matches the recording’s own time axis exactly.

By Eq. (2), $v_a(t) = [1 + m(t)]c_a(t)$ and $v_p(t) = [1 + m(t)]c_p(t)$, where $m(t)$ is the fault modulation function, common to both sensors because both observe the same excitation through different transmission paths (Section 2.3), and $c_a$, $c_p$ are the sensor-specific carriers.

## 6. Proposition 1 (Interior modulation recovery)

For $t$ in the interior of any interval, $I_k, k = 1, \cdots, M$, envelope demodulation of $x(t)$ recovers $[1 + m(t)]$, scaled by the local carrier magnitude.

**Proof.** Let t be interior to $\mathrm{I_k}$. By definition (Eq. (7)), $\mathrm{x(t) = v_\sigma(k)(t) = [1 + m(t)]c_\sigma(k)(t)}$. Provided the interval length L is large relative to the shaft period $1/\mathrm{f_{shaft}}$ (A1), which holds under the stated experimental parameters ($\mathrm{L} = 1$ second per interval at $\mathrm{M} = 4$, against shaft periods of 1/15 s to 1/60 s, so each interval spans many shaft rotations), standard amplitude-modulation envelope demodulation recovers an envelope proportional to $[1 + \mathrm{m(t)}]$, independent of which sensor generated the local carrier $\mathrm{c_\sigma(k)(t)}$.

## 7. Proposition 2 (Boundary discontinuity, quantified)

At each of the $M-1$ interval boundaries $t = kL, x$ transitions between carriers $c_\sigma(k)$ and $c_\sigma(k+1)$, evaluated at the same physical time. This is a genuine discontinuity in carrier magnitude and phase, not in $m(t)$, which remains continuous across the boundary by Proposition 1′s shared-modulation structure. For the parameters used in this study ($M = 4$, a 512-sample embedded signal, STFT with nperseg = 128 and noverlap = 64, yielding 7 analysis frames), exactly 3 of 7 frames, approximately 43%, contain a boundary and are therefore subject to this discontinuity; the remaining 4 of 7 frames fall entirely within a single interval and are unaffected.

**Proof.** With $\mathrm{T_{total}}$ corresponding to 512 samples and $\mathrm{M} = 4$, each interval spans $\mathrm{L} = 128$ samples, placing boundaries at samples 128, 256, and 384. The STFT analysis window, length 128 with hop 64, produces frames starting at samples 0, 64, 128, 192, 256, 320, 384. A frame starting at sample s spans $[\mathrm{s}, \mathrm{s} + 128)$ and contains a boundary at sample B if $\mathrm{s} < \mathrm{B} < \mathrm{s} + 128$. Checking each boundary against each frame start shows the boundary at 128 lies within the frame starting at 64; the boundary at 256 lies within the frame starting at 192; the boundary at 384 lies within the frame starting at 320. No other frame contains a boundary, since the frames starting at 0, 128, 256, and 384 each span exactly one interval by construction. This gives 3 of 7 frames affected, or $3/7 \approx 42.9\%$.

This quantity is shown rather than asserting the boundary effect is negligible, since a computed bound is more defensible than an unstated assumption. Section 4′s classification results provide direct empirical evidence that fault-relevant information survives training despite this fraction of frames carrying a transition artifact: Table 5 shows Condition C reaches Bonferroni-corrected statistical significance against Condition A in Experiment 2 on both tests, with significance on the paired *t*-test alone in Experiments 3 and 4.

## 8. Proposition 3 (The boundary is a sensor handoff, not an arbitrary splice)

Under the physical unit conversion established in Section 3.2, $v_a$ and $v_p$ are both expressed in velocity-equivalent units, m/s, as physically motivated representations of the same vibration process. Each boundary in $x$ is therefore a handoff between two dimensionally consistent estimators of the same physical quantity, not a splice between physically unrelated signals.

**Proof**. By Eqs. (3)–(5), $\mathrm{v_a(t)}$ is obtained by integrating drift-corrected acceleration, yielding units of velocity. By Eq. (6), $\mathrm{v_p(t)}$ is obtained by dividing acoustic pressure by the fixed acoustic impedance $\rho c$, also yielding units of velocity under the plane-wave approximation established in Section 3.2. Both quantities are therefore dimensionally consistent (m/s) at every point in time, regardless of originating sensor. This dimensional consistency does not by itself guarantee $|\mathrm{c_a(t)}| \approx |\mathrm{c_p(t)}|$ at a specific boundary instant, since no amplitude-matching normalization is applied between channels; the strength of this proposition rests on the physical justification used for Eq. (6)’s plane-wave conversion. What it establishes is that the two carriers being switched between are physically comparable quantities under a shared unit convention, rather than arbitrary or incommensurate signals.

Following these normalizations, signals are transformed into time–frequency representations. Conventional Short Time Fourier Transform (STFT) processing is applied using fixed window length. The resulting spectrogram representations are used as inputs for machine learning justification. The proposed methodology focuses on evaluating how unit normalization and structured embedding influence classification stability and harmonic interpretability. Therefore, identical learning configurations are used for experiments to ensure that performance differences are related only to signal representation.

### *8.1. Proposed harmonic loss function*

The UNSE method improves signal representation through unit normalization and structured embedding, but it does not directly guide the learning process toward physically meaningful features. Standard cross-entropy loss only evaluates whether a sample is classified correctly, without considering whether the model's internal representations align with the underlying physics of the machine. To address this limitation, a physics-informed Harmonic Loss (HL) function is proposed as a new contribution, forming the UNSE-HL method.

Rotating machinery faults produce vibration and acoustic responses with energy concentrated at characteristic frequencies. Rotor-related faults excite harmonics of the shaft rotational frequency, while bearing defects produce modulation at fault characteristic frequencies such as the ball pass frequency outer race, the ball pass frequency inner race, the ball spin frequency, and the fundamental train frequency. These frequency locations are determined by machine geometry and operating speed rather than by the dataset in which the signal is collected. Therefore, a properly trained fault diagnosis model should produce feature activations concentrated at these physically meaningful frequency locations regardless of the specific dataset used for training.

Based on this physical principle, the harmonic loss is designed to penalize the model when its intermediate feature activations do not align with known fault frequency locations. Let f(x) denote the intermediate feature maps produced by the convolutional network for an input spectrogram x, where the vertical dimension H corresponds to the frequency axis. The frequency attention a of the model is computed by averaging the feature maps across the channel and time dimensions.

$$\mathrm{a(f)} = \left(\frac{1}{CW}\right) \sum c \sum wf(c, :, w) \tag{8}$$

where C is the number of feature channels and W is the width of the feature map. The frequency attention is then normalized to the range [1] per sample to produce a comparable attention vector across training samples. A harmonic attention mask m is constructed for each sample based on its known shaft frequency fs. The mask assigns high values to frequency bins near shaft harmonics and bearing defect frequencies, and low values elsewhere. The mask value at frequency bin $\omega$ is expressed as

$$\mathrm{m}(\omega) = \sum kwk \bullet \frac{\exp(-\omega - \mathrm{fs} \bullet \mathrm{rk})^2}{2\sigma^2} \tag{9}$$

where rk denotes the harmonic orders and bearing defect frequency ratios, wk represents the relative weighting of each frequency location, and $\sigma$ controls the bandwidth of each harmonic region. The mask is normalized to have a maximum value of 1. The harmonic mask depends only on shaft rotational frequency, not on class label; all four classes receive masks built from the same fixed harmonic orders and defect-frequency ratios, so the mask cannot inject label-dependent prior information into the loss. A sensitivity analysis was conducted at the most bandwidth-constrained operating condition in this study (15 Hz shaft speed, 64 Hz Nyquist frequency). Varying the Gaussian bandwidth from 1 to 8 Hz produces a smooth, monotonic decrease in peak-to-background mask contrast (5.6 to 1.0), with the value used in this study (3 Hz, contrast 1.7) sitting mid-range rather than at a fragile boundary. Varying the number of harmonic orders from 2 to 8 shows the mask saturates at 4 harmonics for this shaft speed, since higher orders fall above the observable frequency range; the choice of 8 harmonic orders is therefore a safe upper bound rather than an active parameter at this condition. Introducing an error between assumed and true shaft frequency, representing a plausible source such as load-induced slip in an induction motor, degrades mask overlap gradually around 99.7% at 0.25 Hz error, 98.8% at 0.5 Hz, 95.6% at 1 Hz, and 85.5% at 2 Hz. This directly addresses robustness to shaft-speed estimation error, since the mask retains over 95% overlap with its true-frequency counterpart for errors up to 1 Hz, a magnitude consistent with typical induction motor slip (Section 3.6). The harmonic loss function is not brittle to the kind of shaft-frequency uncertainty likely to occur in practice. Using the frequency attention vector and the harmonic mask m, two complementary loss terms are defined. The harmonic alignment loss encourages the model to produce high activation at physically meaningful frequency locations

$$\mathscr{L}_{harmonic} = 1 - \frac{\left(\sum \omega a(\omega) \bullet \mathrm{m}(\omega)\right)}{\left(\sum \omega m(\omega)\right)} \tag{10}$$

The sparsity loss discourages the model from relying on activation at non-harmonic frequency regions

$$\mathscr{L}_{sparse} = \frac{\left(\sum \omega a(\omega) \bullet (1 - \mathrm{m}(\omega))\right)}{\left(\sum \omega (1 - \mathrm{m}(\omega))\right)} \tag{11}$$

The complete training loss for the UNSE-HL method combines the classification objective with the proposed harmonic loss terms

$$\mathscr{L}_{total} = \mathscr{L}_{CE} + \lambda \mathrm{h} \cdot \mathscr{L}_{harmonic} + \lambda \mathrm{s} \cdot \mathscr{L}_{sparse} \tag{12}$$

where $\mathscr{L}_{CE}$ is the standard cross-entropy classification loss, and $\lambda \mathrm{h}$ and $\lambda \mathrm{s}$ are weighting coefficients that control the contribution of the harmonic and sparsity terms respectively. From a physical perspective, this equation integrates machinery dynamics knowledge directly into the learning process. The model is required to produce feature activations consistent with the physics of rotating machinery excitation, which prevents the learning algorithm from relying on dataset-specific shortcuts that do not generalize across operating conditions or sensor types. This is important when limited-bandwidth sensors such as cell phone accelerometers are used, where fault signatures are weaker and the model is more likely to overfit to features in the absence of physics guidance. Unlike purely data-driven regularization techniques such as L2 weight decay or dropout, the harmonic loss provides structured physics-based guidance that reinforces modulation patterns associated with actual fault excitation mechanisms.

The UNSE-HL method therefore combines three physics-informed components unit normalization to preserve amplitude proportionality between different sensor types, structured selective embedding to maintain modulation continuity across signal segments, and harmonic loss to enforce physically consistent feature learning during training.

### *8.2. Machine learning setup*

To evaluate the proposed signal representation method on machine learning diagnosis performance, a deep learning algorithm is selected for all experimental conditions. The objective of this is not to develop a new machine learning architecture, but rather to investigate how physics signal normalization and structured embedding affect the interpretability and classification of fault harmonic patterns.

Normalized and selectively embedded signal segments are transformed into time–frequency representations using STFT processing. Spectrogram images are generated using fixed analysis window parameters to ensure consistent resolution across datasets. Due to the limited sampling frequency and reduced signal duration associated with cell phone sensor, the number of spectrogram samples for training is smaller than that obtained from industrial sensor signals. This constraint reflects realistic monitoring scenarios in which sensors have limited data acquisition capability.

For diagnosis comparison ResNet-8 [39] is selected. The use of a compact network structure allows for a fair comparison between sensors while avoiding over-parameterization under limited data conditions. Spectrogram images are resized to a fixed input dimension prior to training, and signal segments of length 512 samples are used to generate consistent feature representations [40].

Training is conducted using a batch size of 16 to provide a balance between convergence stability and computational efficiency, as it is used frequently in condition monitoring fault diagnosis [41]. Identical optimization settings are applied across all signal representation methods to make sure that performance differences are attributed due to the proposed normalization and embedding formulation. Classification accuracy, precision, recall, and F1-score are used to quantify machine learning diagnosis [42].

The ResNet-8 model is trained using the Adam optimizer with a learning rate of $1 \times 10^{-3}$, for 100 epochs. Spectrogram images are resized to $224 \times 224$ pixels prior to input. The harmonic loss weighting coefficients are set to $\lambda \mathrm{h} = 0.5$ and $\lambda \mathrm{s} = 0.3$ based on validation

**Table 1**
Architecture of Machine Learning Algorithm.

| Layer | Output Size | Configuration |
| --- | --- | --- |
| Input | 224 × 224 × 1 | Spectrogram (accelerometer, microphone, 1 channel) |
| Conv1 | 112 × 112 × 16 | 3 × 3, stride 2 |
| ResBlock1 | 56 × 56 × 16 | [3 × 3, 16] × 2 |
| ResBlock2 | 28 × 28 × 32 | [3 × 3, 32] × 2 |
| ResBlock3 | 14 × 14 × 64 | [3 × 3, 64] × 2 |
| GAP + FC | 4 | Global avg pool → dense |

performance. Table 1 shows the detailed architecture of the machine learning algorithm.

This setup provides a controlled experimental environment for assessing how physics signal representation influences fault diagnosis performance under both industrial sensors and cell phone sensors. It is important to emphasize that machine learning is not introduced in this study as a primary methodological contribution. Instead, the classification experimentation is used as an evaluation tool to assess how physics-consistent signal representation influences the observability and preservation of harmonic fault signatures. By maintaining identical learning configurations across all experiments, the diagnostic performance differences can be attributed to the proposed signal processing formulation rather than to variations in model architecture or training strategy. Based on this machine learning is used as a quantitative validation for the effectiveness of the normalization and embedding approach.

## 8.3. Experimental setup

To evaluate the proposed signal representation, a set of controlled experiments is designed using two independent datasets collected under different working conditions and sensor bandwidth. This evaluation strategy provides increase in the difficulty of the fault diagnosis task, beginning with single-dataset classification using industrial-grade instrumentation and building up to combined method testing involving different sensors.

All experiments are conducted under an identical training procedure. Time-series signals are segmented into fixed duration windows and converted into time–frequency representations prior to classification. Four signal representation strategies are compared;

Condition A- Conventional accelerometer representation (unit-normalized velocity-equivalent signal, no embedding).

Condition B- Conventional acoustic representation (unit-normalized velocity-equivalent signal, no embedding).

Condition C- Proposed UNSE representation combining vibration and acoustic signals (unit normalization + selective embedding).

Condition D- Proposed UNSE-HL representation combining vibration and acoustic signals (unit normalization + selective embedding + harmonic loss function)

The four signal representation conditions are structured to function as an ablation study of the proposed methods. Condition A serves as the baseline with unit-normalized acceleration, isolating classification performance from raw sensor data alone. Condition B represents the unit-normalized velocity-equivalent acoustic signal in isolation, allowing the contribution of physics-consistent unit normalization to be assessed independently of the embedding step. Condition C applies both normalization and selective embedding together, capturing the full UNSE formulation. Condition D introduces a physic-based harmonic loss function to allow classification related to machine harmonic characteristics. This four stages allow the effect of each component to be evaluated independently across all four experimental configurations, so that observed performance differences can be based on normalization, embedding, or their combination rather than to model architecture or training variability.

A ResNet-8 convolutional neural network is used as the classification model. Training is conducted using a batch size of 16 to provide a balance for convergence stability as this is commonly used in condition monitoring fault diagnosis. For signal representation, the raw vibration and acoustic measurements are segmented into 4 s windows with 50% overlap, equivalent to a 2 s, to maintain continuity of modulation harmonic content. Each segmented signal is resampled to 512 samples and transformed into a time–frequency representation using STFT with a window length of 128 samples and 64-sample overlap. Resampling is performed via direct linear interpolation without an anti-aliasing filter. A quantitative check comparing this procedure against anti-aliased polyphase resampling shows a reduction in harmonic energy concentration of approximately 3–4 fold across both the highest-decimation-ratio sensor (industrial accelerometer, 42 kHz to 128 Hz effective rate) and the lowest (Samsung Galaxy A50, 490 Hz to 128 Hz), indicating the reported results in Section 4 are likely a conservative estimate of the method's achievable performance rather than an inflated one. To reduce stochastic variability and improve statistical reliability of the reported results, each experiment is repeated using ten independent random seeds. All experiments were conducted using Python with PyTorch on a GPU-enabled environment (NVIDIA A100), ensuring consistent training conditions across all experiments. The complete experimental procedure is depicted in Fig. 3.

For every trial, a group splitting is applied in which signals originating from the same physical machine condition are constrained to remain within a single subset. This results in non-overlapping training, validation, and testing partitions. Final performance metrics are reported as the mean and standard deviation across all trials. The following subsections describe the individual experiments in detail.

### 8.3.1. Experiment 1- UOEMD dataset

The first experiment evaluates the classification performance using only the UOEMD dataset. The dataset has vibration and acoustic signals collected from industrial-grade sensors under controlled laboratory conditions. All available files corresponding to healthy, bearing fault, rotor mechanical fault, and electrical fault categories are included. Constant-speed conditions are used to isolate the effect of signal representation from variability associated with different speeds.

This dataset represents a controlled monitoring scenario in which structural vibration transmission and acoustic radiation are measured using instrumentation with consistent bandwidth characteristics. This experiment mimics industrial diagnosis performance and provides insight into how different signal representations perform when sensor variability is minimal. Although the sensors are of high quality, the four-class task requires the classifier to distinguish between fault categories that share similar harmonic structures, which increases the diagnostic difficulty relative to simple healthy versus faulty classification.

### 8.3.2. Experiment 2- IM-VACD iPhone 13 dataset

The second experiment evaluates fault diagnosis using the cell phone sensor dataset collected with the iPhone 13 device. This device has the lowest accelerometer sampling rate at 100 Hz among the tested phones, which introduces bandwidth limitations for the detection of high-frequency structural responses. Acoustic signals are recorded at 42 kHz but are affected by device positioning variability.

Only constant-speed recordings are used to maintain consistency with the industrial dataset experiment. The classification task includes the same four classes as in Experiment 1. This experiment complements Experiment 1 by evaluating whether the proposed representation maintains performance when applied to sensors with severely limited bandwidth. It provides insight into the effectiveness of the proposed method under the restrictive practical monitoring conditions.

#### *8.3.3. Experiment 3- IM-VACD Samsung galaxy S6 dataset*

The third experiment uses the Samsung Galaxy S6 dataset. This device provides an accelerometer sampling rate of 200 Hz, which captures a wider frequency range than the iPhone 13 but still represents a substantially reduced bandwidth compared to industrial sensors. Acoustic signals are recorded at 42 kHz.

The classification task includes the same four fault categories to maintain a direct comparison across the phone experiments. This experiment represents an intermediate case between low-bandwidth sensors such as the iPhone 13 and higher-bandwidth devices such as the Samsung Galaxy A50. It provides insight into how the proposed representation adapts to different levels of bandwidth restriction.

#### *8.3.4. Experiment 4- IM-VACD Samsung galaxy A50 dataset*

The fourth experiment evaluates the proposed method using the Samsung Galaxy A50 dataset. This device provides an accelerometer sampling rate of 490 Hz, the highest among the tested phones, allowing the capture of higher-frequency structural excitation. Acoustic signals are recorded at 42 kHz.

This experiment complements Experiments 2 and 3 by evaluating the proposed representation under the most favourable cell phone sensor. Although the accelerometer bandwidth remains far below that of industrial sensors, the increased sampling rate provides improved observability of modulation harmonics associated with fault excitation. This experiment provides insight into the diagnostic performance achievable when cell phones with higher-end sensors are used for condition monitoring applications.

#### *8.3.5. Class mapping and file distribution*

For all four experiments, the same four-class structure is used to ensure direct comparability. Table 2 provides the fault code to class mapping used across both datasets, derived from the original dataset labelling conventions.

Fault codes for the two datasets consist of the same fault types including healthy motor (H), faulty bearing (F-B), rotor unbalance (R-U), rotor misalignment (R-M), bowed rotor (B-R), broken rotor bars (K-A), stator winding fault (S-W), and voltage unbalance (V-U). The file breakdown for each class is provided in Table 3.

Train, validation, and test split. For each trial, files are partitioned using a group-based split where all segments from the same original recording are constrained to remain within a single subset. The split ratio is 60% training, 20% validation, and 20% testing. Ten independent random seeds are used, with different group assignments per seed, to make sure that reported performance metrics reflect generalization rather than random data partitioning effects.

Known shaft frequencies. The shaft rotational frequency is assigned directly from the filename speed code. This is consistent with industrial practice where operating speed is a readily available parameter. Reported speeds correspond to nominal, commanded operating speed rather than directly measured rotor speed; induction motors operate below synchronous speed under load due to slip, so true shaft rotational frequency may differ from the nominal value by a small margin. The sensitivity of the harmonic loss function to this type of error is quantified directly in Section 3.4, where mask overlap remains above 95% for shaft-frequency errors up to 1 Hz, a plausible magnitude for slip under the loading conditions used in this study. For UOEMD, speed codes 1 through 4 correspond to 15, 30, 45, and 60 Hz respectively. For IM-VACD, speed codes 1 through 4 correspond to 15, 20, 25, and 30 Hz respectively. These frequencies are used to generate the harmonic attention mask required by the proposed harmonic loss function.

## 9. Results

### *9.1. Envelope analysis*

To provide physical visualization of how accelerometer and acoustic sensors can be compared in terms of signal representation, an envelope spectra corresponding to a representative rotor-unbalance condition are analysed. Fig. 4a and b presents the demodulated spectra obtained from structurally transmitted vibration signals and airborne acoustic recordings. Envelope amplitude in Fig. 4 is expressed in the native physical units of each sensor ($m/s^2$ for the accelerometer, Pa for the microphone) prior to unit conversion, illustrating the scaling mismatch addressed in Section 3.2. Figs. 5 and 6 express both channels in velocity-equivalent units (m/s) following the conversion in Eqs. (3)–(6), with no additional amplitude rescaling applied.

**Table 2**
Four- class fault mapping from original dataset fault codes.

| Class | Class label | UOEMD fault codes | IM-VACD fault codes |
| --- | --- | --- | --- |
| 0 | Bearing | F-B | F-B |
| 1 | Electrical | K-A, S-W, V-U | K-A, S-W, V-U |
| 2 | Healthy | H | H |
| 3 | Rotor Mechanical | R-U, R-M, B-R | R-U, R-M, B-R |

**Table 3**
File distribution per experiment and per class (constant-speed conditions only).

| Class | Experiment 1 (UOEMD) | Experiment 2 (iPhone 13) | Experiment 3 (Samsung S6) | Experiment 4 (Samsung A50) |
| --- | --- | --- | --- | --- |
| Healthy | 8 files | 4 files | 8 files | 8 files |
| Bearing | 8 files | 4 files | 8 files | 8 files |
| Rotor Mechanical | 24 files (3 fault types × 8 files) | 12 files (3 × 4) | 24 files (3 × 8) | 24 files (3 × 8) |
| Electrical | 24 files (3 fault types × 8 files) | 12 files (3 × 4) | 24 files (3 × 8) | 24 files (3 × 8) |
| Total | 64 files | 32 files | 64 files | 64 files |

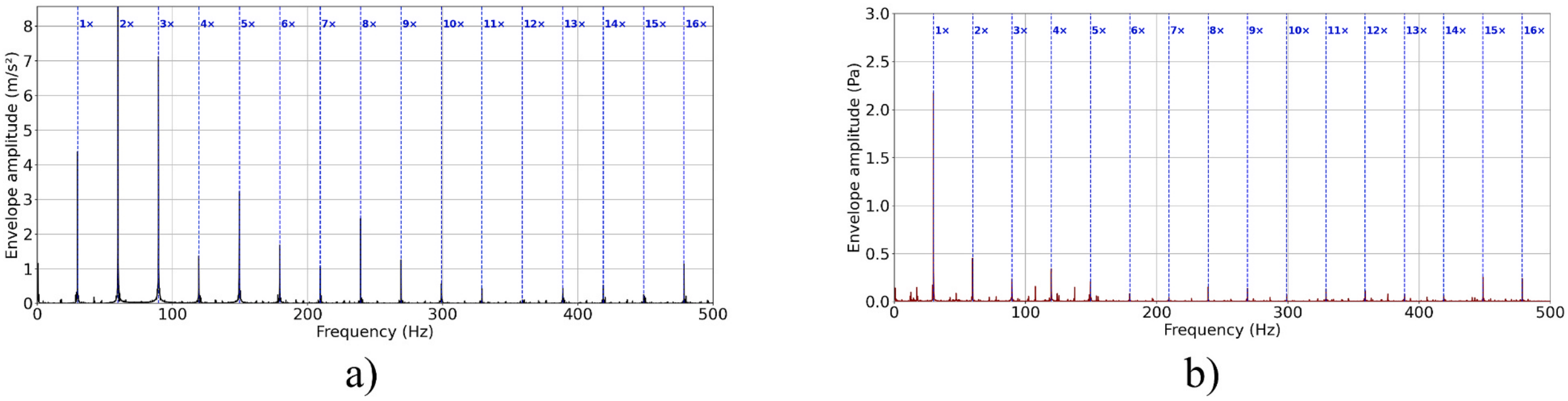

**Fig. 4.** Envelope spectra of dataset 1 using loaded rotor unbalance at 30 Hz constant speed [38]. a) Industrial accelerometer 1, b) Acoustic sensor. Dashed vertical lines indicate shaft rotational frequency harmonics associated with rotor unbalance, where the amplitude of integer multiples of the shaft frequency are used to identify and characterize the fault.

For vibration acceleration signals acquired using industrial sensors (dataset 1), the envelope spectrum has dominant harmonic peaks located at the shaft rotational frequency and its multiples. These spectral components are consistent with periodic excitation associated with rotor mass eccentricity. In contrast, the envelope spectrum derived from acoustic pressure measurements showed similar harmonic locations but with different amplitude distribution. This difference is attributed to attenuation along airborne transmission pathways and variations in sensor sensitivity.

After transforming both types of sensors to equivalent vibration velocity representation and application of the proposed unit normalization formulation, the envelope spectra showed improved harmonic alignment. As illustrated in Fig. 5a and b and Fig. 6a–f, the shaft rotational frequency component associated with rotor unbalance became observable in both vibration and acoustic signals across sensors. Furthermore, the energy distribution among harmonic orders is preserved allowing meaningful comparison of signals between the two types of sensors. These observations confirm that physics normalization of modulation fault signatures reduces variability introduced by sensor dependent amplitude scaling.

Quantitative evaluation of harmonic observability, using peak-to-noise-floor SNR and harmonic energy ratio computed from the envelope spectrum, confirms this improvement for the industrial accelerometer where harmonic SNR increases from 55.2 dB (raw) to 85.7 dB (converted), an approximately 30 dB gain, following the true shaft frequency estimated directly from the signal (29.8 Hz against a nominal 30 Hz, consistent with induction motor slip under load). The industrial acoustic channel shows no change in either metric (61.35 dB raw and converted), consistent with the scalar nature of the pressure-to-velocity conversion discussed in Section 3.2. For the cell phone accelerometers, however, this same quantification shows harmonic SNR decreasing after conversion for all three devices (iPhone 13: 11.6 to −1.7 dB; Samsung Galaxy S6: 9.5 to 6.3 dB; Samsung Galaxy A50: 21.7 to 15.4 dB), with energy ratio changes that are inconsistent in direction across devices. This is attributed to the integration step in Eq. (5), which disproportionately amplifies low-frequency content; for the high-SNR industrial sensor this amplification affects genuine harmonic content more than noise, while for the lower-SNR phone accelerometers it can amplify residual noise in the same frequency region as the fundamental. Physics unit conversion should therefore not be interpreted as improving raw signal quality for bandwidth-limited accelerometers; its role in this study is to place signals on a common physical scale enabling multi-sensor embedding (Section 3.3) and physics-guided loss supervision (Section 3.4), where Table 5 shows the resulting diagnostic gains are established with direct statistical evidence, independent of whether unit conversion improves single-channel SNR.

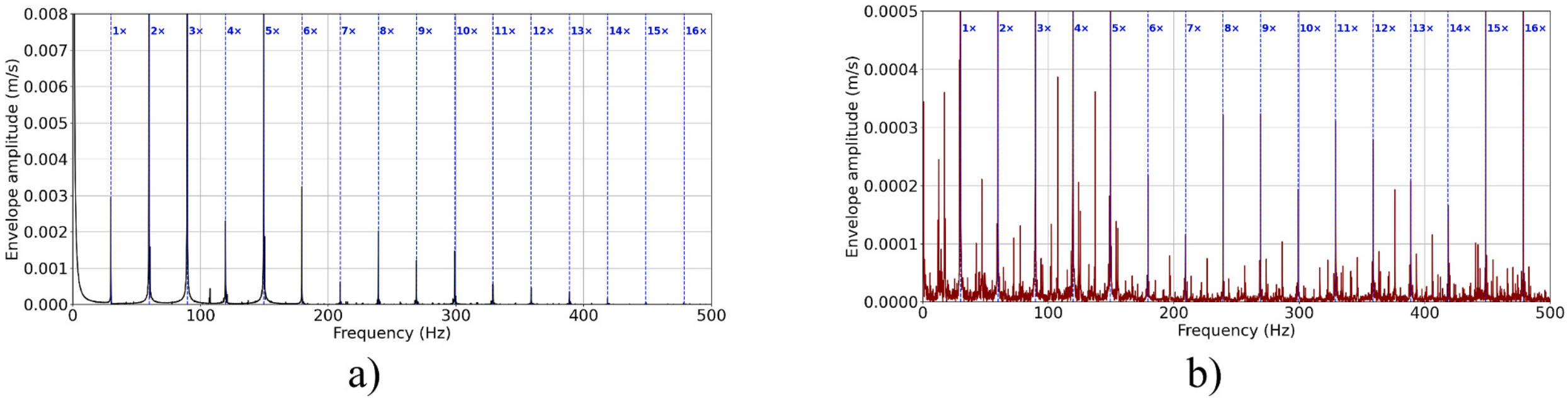

**Fig. 5.** Unit-converted envelope spectra using dataset 1 with loaded rotor unbalance at 30 Hz constant speed [38]. a) Accelerometer 1, b) Microphone. Dashed vertical lines indicate shaft rotational frequency harmonics associated with rotor unbalance, where the amplitude of integer multiples of the shaft frequency are used to identify and characterize the fault.

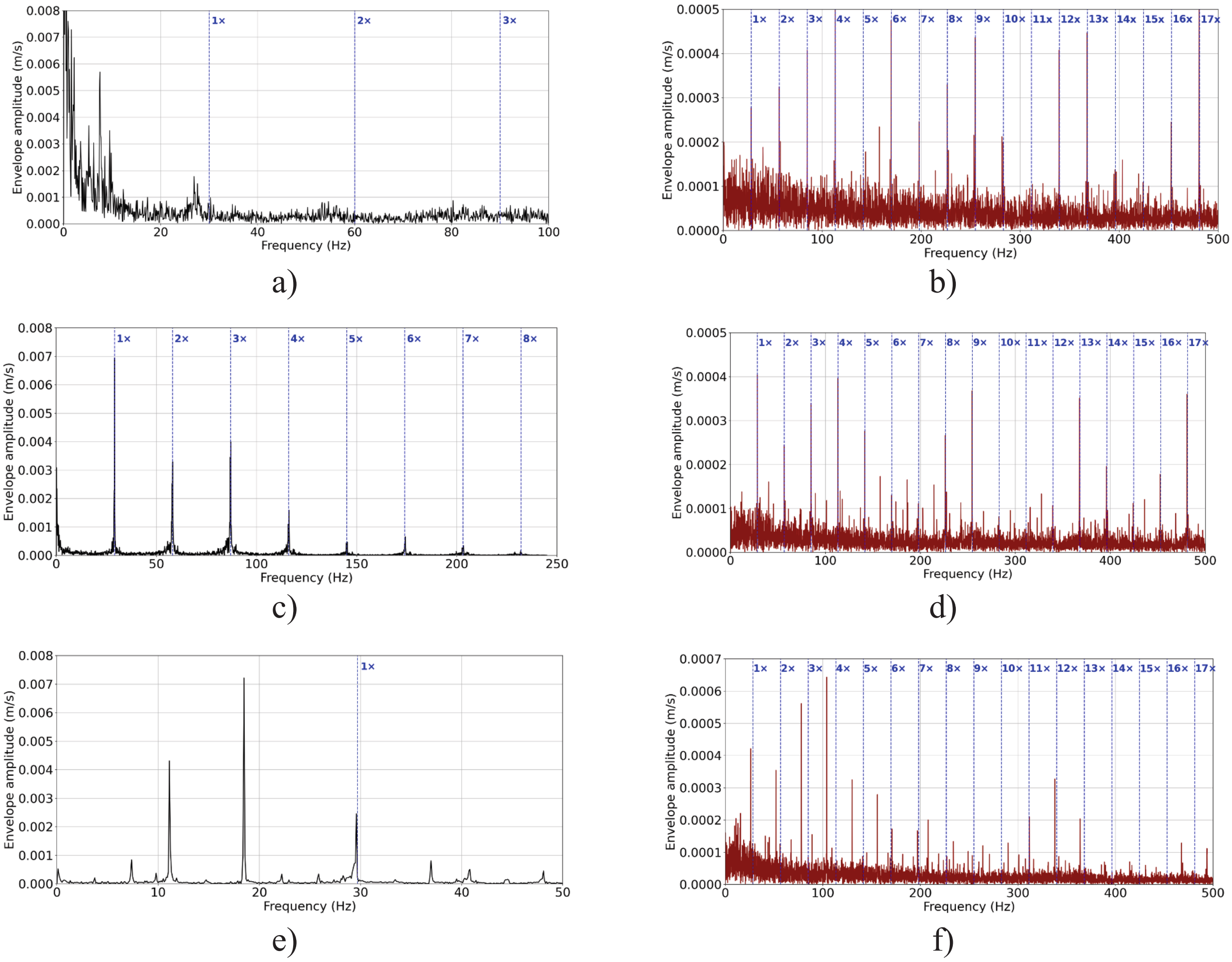

**Fig. 6.** Unit-converted envelope spectra using dataset 2 with rotor unbalance at 30 Hz constant speed [38]. Samsung Galaxy S6 a) accelerometer z-axis, b) microphone. Samsung Galaxy A50 c) accelerometer z-axis, d) microphone. iPhone 13 e) accelerometer z-axis, f) microphone. Dashed vertical lines indicate shaft rotational frequency harmonics associated with rotor unbalance, where the amplitude of integer multiples of the shaft frequency are used to identify and characterize the fault.

When signals obtained from cell phone sensors are analysed, the envelope spectra retained some harmonics associated with rotor rotational speed. Higher-order harmonics are less pronounced due to bandwidth limitations for cell phone accelerometers. Acoustic signals from cell phone devices showed increased sensitivity to electromagnetic excitation harmonics but reduced visibility of structurally induced defect signatures.

Prior to classification, a signal quality assessment is performed on the cell phone envelope spectra in Fig. 6 to determine which devices provide diagnostically usable signals. Two exclusion criteria are applied (1) broadband noise floor elevation that obscures harmonic structure, and (2) spurious periodic peaks unrelated to motor excitation frequencies. The Samsung Galaxy S6 (Fig. 6a and b) exhibits an elevated noise floor across the full frequency range in both accelerometer and microphone channels, consistent with internal sensor degradation, which prevents reliable harmonic identification. The iPhone 13 accelerometer (Fig. 6e) shows regularly spaced peaks at 10 Hz intervals that do not correspond to any motor excitation frequency or bearing characteristic frequency these are attributed to structural resonance of the steel mounting adapter, which was not in direct contact with the motor housing due to space constraints in the test rig (Fig. 7). This attribution is supported by direct observation during data collection: the mounting adapter was visibly unstable during iPhone 13 recordings due to the space constraints preventing rigid contact with the motor housing, consistent with the structural resonance interpretation. This observation, together with the regular peak spacing inconsistent with any known motor excitation or bearing characteristic frequency, provides converging evidence for this attribution, though a dedicated unloaded resonance characterization of the mounting adapter was not performed and is identified as useful confirmatory follow-up work. The iPhone 13 microphone (Fig. 6f) does not have this, however excluding the accelerometer channel alone would create an asymmetric sensor configuration inconsistent with the dual-sensor UNSE-HL framework. The Samsung Galaxy A50 (Fig. 6c and d) passes both criteria. All microphone signals from the tested devices captured motor speed harmonics, confirming that acoustic sensor remains viable across different cell phones even when accelerometer quality varies.

The number of visible harmonics in each accelerometer subplot is limited by the Nyquist frequency of the respective device. The Samsung Galaxy S6 at 200 Hz sampling has 3 harmonics, the Samsung Galaxy A50 at 490 Hz includes 8 harmonics, and the iPhone 13 at 100 Hz includes a single harmonic. All microphone subplots are not subject to this constraint. The iPhone 13 microphone (Fig. 6f) shows peaks inconsistent with shaft rotational harmonics, attributed to structural resonance of the steel mounting adapter (Fig. 7) which was not in direct contact with the motor housing.

### *9.2. Machine learning ablation study*

Diagnostic classification performance is evaluated using identical learning configurations for all signal representation strategies to allow for fair comparison. Table 4 and Fig. 8 summarize the results obtained across four experimental configurations. The experiments are designed to increase classification complexity while maintaining comparable signal acquisition conditions.

The four conditions in Table 4 are interpreted as a sequential ablation of the UNSE-HL components. Condition A uses the unit-normalized accelerometer signal without any embedding, serving as the conventional baseline. Condition B is the conventional unit normalized acoustic analysis. Condition C introduces the proposed UNSE representation by combining both vibration and acoustic signals through unit normalization and selective embedding, isolating the contribution of structured multi-sensor segment construction. Condition D extends this with the addition of a harmonic loss function, forming the proposed UNSE-HL method. Performance differences between conditions are therefore attributable to individual components rather than to model architecture or training configuration.

Experiment 1 includes the UOEMD industrial sensor dataset for a four-class fault diagnosis task. This experiment represents the baseline diagnostic scenario in which signals are collected using high-bandwidth instrumentation under controlled operating conditions (results seen in Fig. 8a). Condition A (62.57% $\pm$ 16.72) and Condition B (52.40% $\pm$ 11.05) achieve moderate classification performance, with the acoustic-only normalized representation performing lower than the accelerometer-only normalized baseline, suggesting that unit normalization of a single sensor channel alone is insufficient when the accelerometer captures stronger structural modulation content. Condition C (69.52% $\pm$ 15.03) recovers and exceeds the Condition A baseline through the addition of selective embedding, confirming that structured multi-sensor segment construction improves the representation of physically relevant modulation features. The full proposed configuration, Condition D (79.61% $\pm$ 8.59), achieves the highest mean accuracy alongside the lowest standard deviation across all four conditions, demonstrating that the harmonic-aware loss function provides both improved diagnosis accuracy and substantially greater classification stability when combined with unit normalization and selective embedding.

Experiment 2 is conducted on the IM-VACD iPhone 13 dataset at constant operating speeds. As shown in Fig. 8b, all four conditions achieve relatively low classification performance, with Condition A (39.38% $\pm$ 22.51) and Condition B (42.57% $\pm$ 24.67) showing high variance across seeds. Condition C (44.81% $\pm$ 18.61) reduces variability through selective embedding, and the full UNSE-HL configuration in Condition D (48.37% $\pm$ 16.11) achieves the highest mean accuracy with the lowest standard deviation, indicating that each added component contributes incrementally to both performance and stability. Absolute accuracy remains modest for this four- class task given the severe bandwidth limitation of this device, and these results should be interpreted as evidence of relative improvement rather than as demonstrating reliable fault identification at this accuracy level.

Experiment 3 evaluates the smartphone dataset using the Samsung Galaxy S6, representing a practically constrained monitoring scenario with reduced accelerometer bandwidth. As shown in Fig. 8b, conventional representations in Condition A (49.63% ± 17.37) and Condition B (50.00% ± 19.91) perform similarly with high variance, indicating that neither the normalized accelerometer nor the normalized acoustic signal alone provides sufficient discriminative information under bandwidth-limited conditions. Condition C (52.34% ± 10.57) improves stability through multi-sensor embedding, while Condition D (58.00% ± 11.08) achieves the highest accuracy with further improvement in consistency, indicating that the harmonic loss function provides measurable benefit even when sensor bandwidth is limited, though absolute accuracy at this level remains insufficient to support strong claims of reliable fault identification for this device.

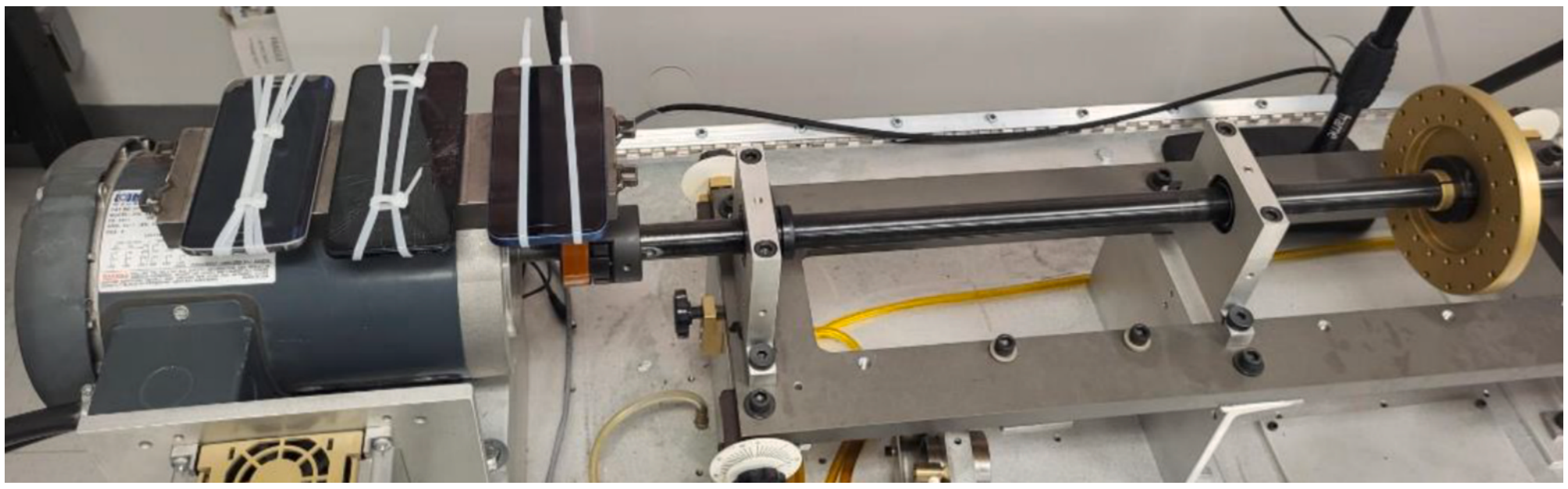

**Fig. 7.** Experimental setup of the induction motor test rig for IM-VACD.

**Table 4**
Experimental performance results.

| Condition | Signal representation | Experiment | Test accuracy (%) and standard deviation | Precision | Recall | F1-score |
|---|---|---|---|---|---|---|
| A | Conventional representation (accelerometer) | Experiment 1 | 62.57 ± 16.72 | 0.603 | 0.611 | 0.602 |
| B | Conventional representation (acoustic) | | 52.40 ± 11.05 | 0.534 | 0.527 | 0.519 |
| C | UNSE | | 69.52 ± 15.03 | 0.653 | 0.671 | 0.662 |
| D | Proposed UNSE-HL (accelerometer + acoustic) | | 79.61 ± 8.59 | 0.783 | 0.773 | 0.778 |
| A | Conventional representation (accelerometer) | Experiment 2 | 39.38 ± 22.51 | 0.375 | 0.381 | 0.376 |
| B | Conventional representation (acoustic) | | 42.57 ± 24.67 | 0.423 | 0.447 | 0.426 |
| C | UNSE (accelerometer + acoustic) | | 44.81 ± 18.61 | 0.426 | 0.438 | 0.431 |
| D | Proposed UNSE-HL (accelerometer + acoustic) | | 48.37 ± 16.11 | 0.473 | 0.467 | 0.462 |
| A | Conventional representation (accelerometer) | Experiment 3 | 49.63 ± 17.37 | 0.492 | 0.457 | 0.476 |
| B | Conventional representation (acoustic) | | 50.00 ± 19.91 | 0.486 | 0.470 | 0.478 |
| C | UNSE (accelerometer + acoustic) | | 52.34 ± 10.57 | 0.516 | 0.549 | 0.534 |
| D | Proposed UNSE-HL (accelerometer + acoustic) | | 58.00 ± 11.08 | 0.564 | 0.578 | 0.584 |
| A | Conventional representation (accelerometer) | Experiment 4 | 57.53 ± 18.59 | 0.556 | 0.583 | 0.571 |
| B | Conventional representation (acoustic) | | 62.76 ± 20.61 | 0.610 | 0.624 | 0.623 |
| C | UNSE (accelerometer + acoustic) | | 65.83 ± 7.52 | 0.646 | 0.655 | 0.643 |
| D | Proposed UNSE-HL (accelerometer + acoustic) | | 75.28 ± 8.03 | 0.743 | 0.748 | 0.736 |

Experiment 4 uses the IM-VACD Samsung Galaxy A50 data. As shown in Fig. 8b, this experiment produces the clearest separation between conditions. Condition A (57.53% ± 18.59) and Condition B (62.76% ± 20.61) both exhibit high variance, reflecting sensitivity to dataset-dependent feature distributions. Condition C (65.83% ± 7.52) achieves a substantial reduction in standard deviation alongside improved mean accuracy, and Condition D (75.28% ± 8.03) provides the strongest overall performance, confirming that the full UNSE-HL method generalizes most when 8 fault harmonics are present in sensor data.

To verify that the observed performance differences are not attributable to random initialization or data partitioning, paired statistical tests are conducted across the ten independent seeds for each experiment. Table 5 reports paired *t*-test and Wilcoxon signed-rank test p-values for each condition against the Condition A baseline. After Bonferroni correction for the three comparisons performed per experiment ($\alpha = 0.05/3 = 0.0167$), applied to both the paired *t*-test and Wilcoxon signed-rank test, Condition D reaches significance in Experiments 1 and 2, and Condition C reaches significance in Experiment 2, with a significant *t*-test result but non-significant Wilcoxon result in Experiments 3 and 4. Condition B does not reach significance in any experiment, before or after correction. In every experiment, at least one component of the proposed framework, selective embedding, harmonic loss, or both, shows a statistically significant improvement over the accelerometer baseline on at least one corrected test, and the direction of improvement is consistent across all four experiments and both conditions. The strength of this significance varies by dataset, consistent with the harmonic-observability pattern discussed in Section 5 which consists of gains that are most robust where more fault harmonics fall within the sensor's bandwidth (Experiments 1 and 2) and comparatively weaker where bandwidth is more limited (Experiments 3 and 4).

The magnitude of standard deviation observed across conditions, particularly for Conditions A and B in Fig. 8, requires an explanation. Three factors specific to this study’s design contribute to this variability. First, dataset sizes are limited (32 to 64 files per experiment, Table 3), and the group-based splitting required to prevent data leakage means each of the ten random seeds partitions a small pool of physical recordings differently; with test sets as small as six to thirteen files depending on the split, a small number of misclassified recordings produces a large swing in reported accuracy. Second, quantitative evaluation in Section 4.1 shows that physics-based unit conversion, while substantially improving harmonic SNR for the industrial accelerometer, does not consistently improve and can reduce single-channel harmonic SNR for the cell phone accelerometers; Conditions A and B, which do not include selective embedding or harmonic loss, are therefore more directly exposed to this sensor-dependent SNR variability across seeds. Third, the effect size analysis in Section 4.3 indicates that several performance differences are of moderate to large magnitude but are evaluated with only ten seeds, a sample size that produces correspondingly wide confidence intervals around the estimated effect.

The proposed UNSE-HL method (Condition D) directly addresses this instability rather than merely reporting it. Across all four experiments, Condition D achieves the lowest standard deviation among the four conditions (Table 4), with substantial reductions relative to Condition A, for example from 16.72 to 8.59 percentage points in Experiment 1 and from 18.59 to 8.03 in Experiment 4. This is consistent with the harmonic loss function constraining feature activations toward physically meaningful frequency locations that are stable across seeds and data partitions, rather than allowing the network to rely on partition features.

A direct classification-level comparison (Table 6) shows no statistically significant difference in accuracy between naive and polyphase resampling for Conditions C and D in Experiment 1 and Experiment 4, the two experiments representing the highest and lowest sensor decimation ratios in this study and therefore the conditions most exposed to aliasing risk in either direction. This indicates the main conclusions of this study are not materially altered by the choice of resampling procedure at the bounds of the decimation-ratio range tested. Conditions A and B are not included in this comparison because their pipeline generates spectrogram inputs via native-rate STFT followed by image-domain resizing (Section 3.6), rather than time-domain resampling to a fixed sample count, and are therefore not exposed to the aliasing mechanism raised in this comment. Extending the polyphase comparison to Experiments 2 and 3 was not performed in this revision and is left as follow-up validation.

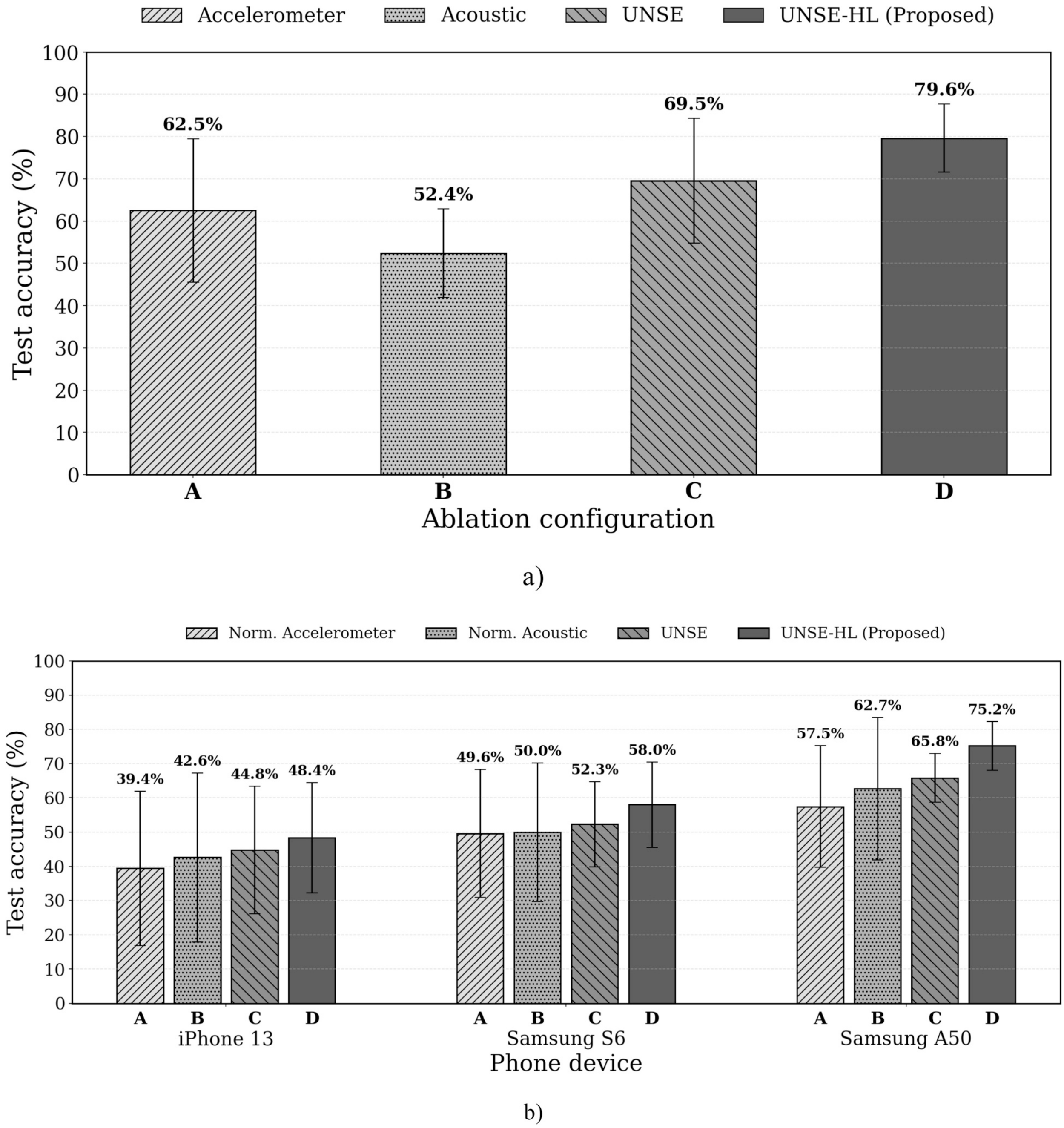

**Fig. 8.** Comparison of diagnostic test accuracy across the four experimental configurations. Whiskers represent one standard deviation computed from ten independent random seed trials. The proposed UNSE-HL representation demonstrates improved robustness in all 4 experiments. a) Experiment 1- UOEMD 4 classification problem, b) Experiment 2, 3, and 4- IM-VACD 4 classification problem.

### 9.3. Proposed method compared to feature and decision fusion baselines

The Samsung Galaxy A50 is selected due to its best test accuracies for the fusion comparison analysis based on the ablation results in

**Table 5**
Paired statistical test results for experimental performance.

| Condition | Signal representation | Experiment | Test accuracy (%) and standard deviation | t-p | w-p |
|---|---|---|---|---|---|
| A | Conventional representation (accelerometer) | Experiment 1 | 62.57 ± 16.72 | base | base |
| B | Conventional representation (acoustic) | | 52.40 ± 11.05 | 0.019 | 0.027 |
| C | UNSE | | 69.52 ± 15.03 | 0.046 | 0.049 |
| D | Proposed UNSE-HL (accelerometer + acoustic) | | 79.61 ± 8.59 | 0.009 | 0.016 |
| A | Conventional representation (accelerometer) | Experiment 2 | 39.38 ± 22.51 | base | base |
| B | Conventional representation (acoustic) | | 42.57 ± 24.67 | 0.079 | 0.091 |
| C | UNSE (accelerometer + acoustic) | | 44.81 ± 18.61 | 0.005 | 0.008 |
| D | Proposed UNSE-HL (accelerometer + acoustic) | | 48.37 ± 16.11 | 0.003 | 0.006 |
| A | Conventional representation (accelerometer) | Experiment 3 | 49.63 ± 17.37 | base | base |
| B | Conventional representation (acoustic) | | 50.00 ± 19.91 | 0.234 | 0.470 |
| C | UNSE (accelerometer + acoustic) | | 52.34 ± 10.57 | 0.015 | 0.023 |
| D | Proposed UNSE-HL (accelerometer + acoustic) | | 58.00 ± 11.08 | 0.018 | 0.025 |
| A | Conventional representation (accelerometer) | Experiment 4 | 57.53 ± 18.59 | base | base |
| B | Conventional representation (acoustic) | | 62.76 ± 20.61 | 0.065 | 0.084 |
| C | UNSE (accelerometer + acoustic) | | 65.83 ± 7.52 | 0.015 | 0.036 |
| D | Proposed UNSE-HL (accelerometer + acoustic) | | 75.28 ± 8.03 | 0.021 | 0.040 |

**Table 6**
Naive vs. Polyphase resampling, conditions C and D.

| Experiment | Condition | Resampling | Test accuracy (%) ± standard deviation | t-p | w-p |
|---|---|---|---|---|---|
| Experiment 1 | C | Naive (Table 4) | 69.52 ± 15.03 | — | — |
| | | Polyphase | 70.01 ± 13.31 | 0.9341 | 0.7695 |
| | D | Naive (Table 4) | 79.61 ± 8.59 | — | — |
| | | Polyphase | 80.12 ± 7.81 | 0.9052 | 0.9751 |
| Experiment 4 | C | Naive (Table 4) | 65.83 ± 7.52 | — | — |
| | | Polyphase | 62.74 ± 7.62 | 0.4091 | 0.4922 |
| | D | Naive (Table 4) | 75.28 ± 8.03 | — | — |
| | | Polyphase | 75.78 ± 9.41 | 0.8901 | 0.7695 |

Fig. 8b, where it achieves the highest accuracy and lowest variance across all four conditions relative to the iPhone 13 and Samsung Galaxy S6. This selection is therefore driven by performance evidence rather than device preference, and results for all four experiments are included in Fig. 8b for transparency.

To contextualise the proposed method against established multi-sensor fusion strategies, Table 7 and Fig. 9 present a comparison of UNSE-HL against conventional single-sensor representations, feature-level fusion, and decision-level fusion using the Samsung Galaxy A50 dataset. Feature fusion (66.41% ± 10.21) and decision fusion (64.98% ± 19.57) both improve over the single-sensor accelerometer baseline (57.53% ± 18.59), confirming that combining vibration and acoustic information provides diagnostic benefit regardless of the fusion strategy. However, decision fusion exhibits substantially higher variance than feature fusion, suggesting that independently trained classifiers are sensitive to the limited bandwidth of the smartphone accelerometer channel. UNSE without the harmonic loss (65.83% ± 7.52) achieves comparable mean accuracy to feature fusion while producing the lowest standard deviation among all non-proposed methods, demonstrating that physics-consistent normalization and selective embedding improve classification stability beyond what is achieved through simple feature concatenation. The proposed UNSE-HL configuration (75.28% ± 8.03) outperforms the feature and decision fusion baselines evaluated in this study in both mean accuracy and consistency, indicating that the harmonic loss function provides a measurable advantage over these conventional fusion strategies. This comparison does not include classical machinery diagnosis approaches such as envelope-feature classifiers, spectral kurtosis-based band selection, order-domain features, or cyclostationary indicators, nor deep learning baselines such as attention-based networks or domain adaptation methods for cross-sensor diagnosis; comparison against these methods is identified as necessary follow-up work before a broader claim of superiority over the state of the art can be supported.

Paired statistical tests are conducted to evaluate whether the performance differences between fusion strategies are systematic across the ten independent seeds. As reported in Table 8, the proposed UNSE-HL method achieves statistical significance against the feature fusion baseline on both the paired *t*-test ($p = 0.0003$) and Wilcoxon signed-rank test ($p = 0.0009$), confirming that the observed accuracy improvement is not attributable to random variation. This fusion comparison is conducted on the Samsung Galaxy A50 dataset only, selected as the best-performing smartphone in the ablation study (Section 4.2). It establishes that UNSE-HL outperforms conventional feature and decision fusion for this specific device and should be treated as a preliminary result rather than a finding generalized across smartphone sensors. Extending this comparison to the iPhone 13 and Samsung Galaxy S6 datasets is identified as necessary follow-up work before a general claim about smartphone-based fusion performance can be supported. This result demonstrates that physics-informed normalization, structured embedding, and harmonic-guided loss provide a measurable advantage over conventional fusion approaches that lack explicit physics constraints.

**Table 7**
Samsung Galaxy A50 statistical results of UNSE-HL compared to conventional feature-level and decision-level fusion baselines.

| Signal representation | Test accuracy (%) and standard deviation | Precision | Recall | F1-score |
|---|---|---|---|---|
| Conventional representation (accelerometer) | 57.53 ± 18.59 | 0.556 | 0.583 | 0.571 |
| Conventional representation (acoustic) | 62.76 ± 20.61 | 0.610 | 0.624 | 0.623 |
| Feature Fusion (accelerometer + acoustic) | 66.41 ± 10.21 | 0.662 | 0.658 | 0.647 |
| Decision Fusion (accelerometer + acoustic) | 64.98 ± 19.57 | 0.648 | 0.631 | 0.647 |
| UNSE (accelerometer + acoustic) | 65.83 ± 7.52 | 0.646 | 0.655 | 0.643 |
| Proposed UNSE-HL (accelerometer + acoustic) | 75.28 ± 8.03 | 0.743 | 0.748 | 0.736 |

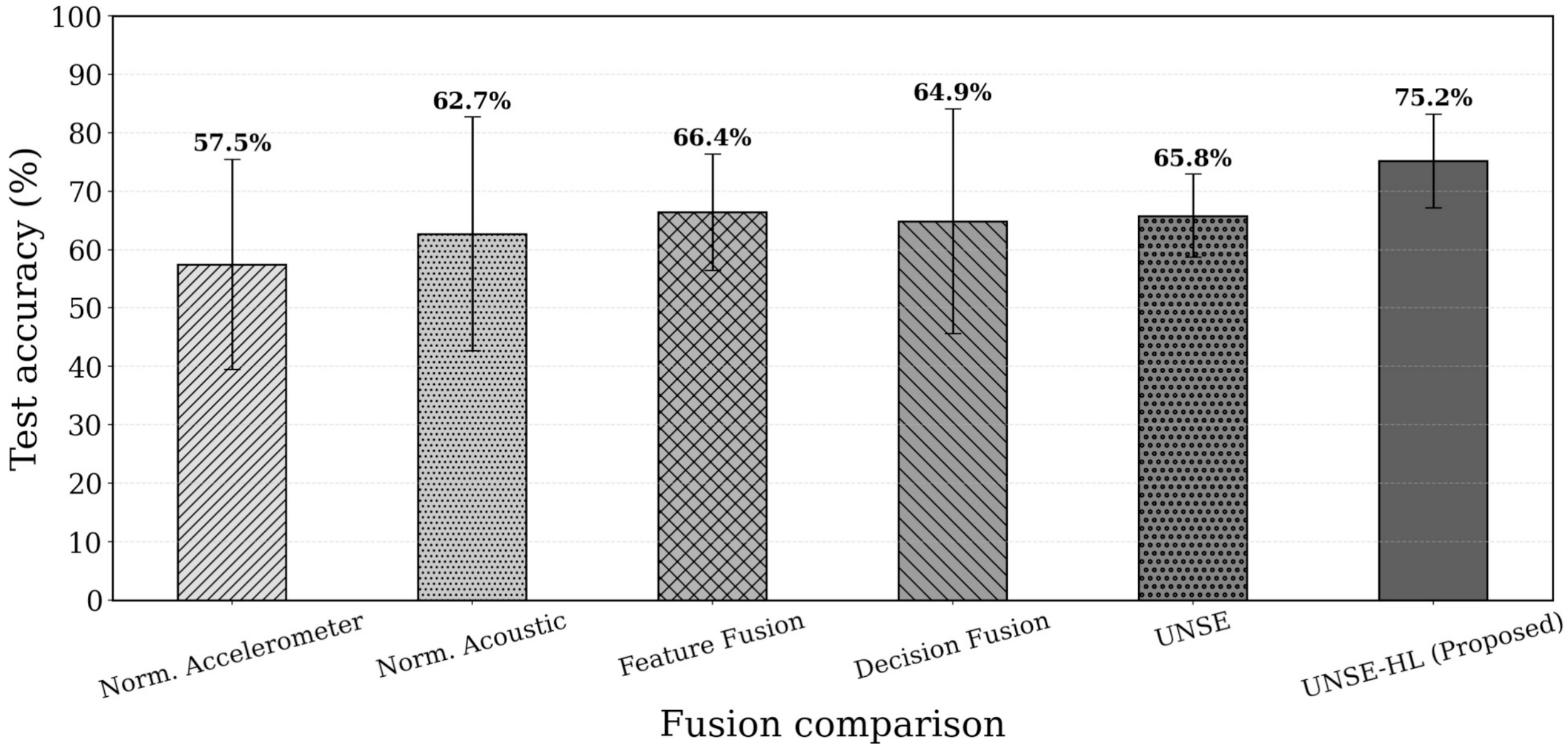

**Fig. 9.** Comparison of baseline, feature and decision fusion methods, and proposed UNSE-HL method using Samsung Galaxy A50.

**Table 8**
Paired statistical test results against feature fusion baseline for Samsung Galaxy A50.

| Method | Test accuracy (%) and standard deviation | t-p | w-p |
| --- | --- | --- | --- |
| Feature Fusion (accelerometer + acoustic) | 66.41 ± 10.21 | base | base |
| Decision Fusion (accelerometer + acoustic) | 64.98 ± 19.57 | 0.0005 | 0.0020 |
| UNSE (accelerometer + acoustic) | 65.83 ± 7.52 | 0.0002 | 0.0008 |
| Proposed UNSE-HL (accelerometer + acoustic) | 75.28 ± 8.03 | 0.0003 | 0.0009 |

Table 9 compares the physics-based unit conversion (Section 3.2) versus raw acceleration, z-score normalization, min–max normalization and RMS normalization without physical unit conversion. Accelerometer channel across all four experiments, accelerometer only, no embedding. Paired statistical tests using the same methodology as in Table 5, show that physics unit conversion performs significantly better than raw and z-score normalization in Experiment 3 ($p < 0.05$ for both tests) and than z-score normalization alone in Experiment 2 (*t*-test $p = 0.045$). Differences in Experiment 1 and Experiment 4 do not reach significance, though several comparisons in Experiment 4 come close to the threshold (RMS: t-p = 0.058; z-score: t-p = 0.095). Physics unit conversion has the highest average accuracy in 3 out of 4 experiments, and the lowest standard deviation in 2 out of 4. These results show that unit-consistent physical conversion offers a real, if not always statistically conclusive, advantage over generic statistical normalization at the single-sensor level. The much larger and more consistently significant improvements reported in Table 5 are due to the addition of selective embedding and harmonic loss (Condition C to D), rather than normalization choice. Table 10 reports the corresponding paired *t*-test and Wilcoxon signed-rank test p-values for each comparison, following the same methodology as Table 5. Because four comparisons are performed per experiment against the physics unit-conversion baseline, a Bonferroni correction ($\alpha = 0.05/4 = 0.0125$) is applied to account for multiple comparisons. Under this stricter threshold, only the comparison against raw acceleration in Experiment 3 remains significant (t-p = 0.0083). Effect sizes (Cohen's d, paired) for the remaining comparisons range from negligible (d = 0.00, Experiment 1 vs. z-score) to large (d = 1.07, Experiment 3 vs. raw), with several comparisons in the moderate-to-large range (d = 0.6–0.8) that do not reach corrected significance. This pattern, meaningful effect sizes alongside limited significance after correction, is consistent with the study being underpowered at ten seeds to reliably detect effects of this magnitude, rather than indicating an absence of a real effect. Ninety-five percent confidence intervals for the mean paired difference span zero for all comparisons except Experiment 3 versus raw ([0.051, 0.261]), reflecting this same limitation.

**Table 9**
Normalization strategy comparison for the accelerometer channel across all four experiments, showing test accuracy (%) and standard deviation for raw acceleration, statistical normalization methods, and the proposed physics-based unit conversion.

| Preprocessing Condition | Experiment 1 (UOEMD) | Experiment 2 (iPhone 13) | Experiment 3 (Samsung S6) | Experiment 4 (Samsung A50) |
| --- | --- | --- | --- | --- |
| Raw | 68.11 ± 10.65 | 43.34 ± 15.13 | 36.54 ± 9.62 | 60.58 ± 7.26 |
| Z-score | 64.43 ± 11.87 | 31.91 ± 15.80 | 43.66 ± 9.69 | 58.46 ± 10.99 |
| Min-Max | 64.63 ± 12.95 | 36.67 ± 18.57 | 49.23 ± 13.55 | 61.54 ± 14.47 |
| RMS (No Unit Conversion) | 66.52 ± 9.80 | 31.91 ± 20.32 | 40.00 ± 11.40 | 57.88 ± 11.74 |
| Physics Unit Conversion | 64.51 ± 12.63 | 46.36 ± 15.00 | 52.15 ± 7.78 | 65.62 ± 5.46 |

## 10. Discussion

The results presented in this study demonstrate that physics signal representation plays an important role in identifying harmonic signatures when integrating vibration and acoustic signals into machine learning diagnosis for condition monitoring. The envelope analysis of rotor unbalance showed that although both sensors capture periodic excitation related to shaft rotational frequency, differences in transmission behaviour and sensor scaling influence the distribution of harmonics. Structural vibration signals provided stronger visibility of resonance excited harmonics, whereas acoustic signals are more sensitive to electromagnetic excitation. These findings are consistent with established understanding of rotating machinery dynamics, where excitation sources propagate through structural and airborne pathways before being observed at the sensor location.

The proposed UNSE-HL method improved harmonic energy distribution across sensors. By transforming both vibration acceleration and acoustic pressure into equivalent velocity units, the normalization process maintained the relationship between excitation forces and signal responses. From a signal physics perspective, this allowed the comparison of modulation spectral features without distortions associated with transmission attenuation. The improved consistency observed in envelope spectra after normalization confirms that maintaining the same units in signal representation is essential when combining multiple different sensors for diagnosis.

The proposed UNSE-HL method also improved the representation of excitation in time–frequency analysis. Conventional sequential segmentation focuses on localized amplitude fluctuations within a continuous signal window. This leads machine learning algorithms to focus on transient variations rather than modulations. In contrast, the proposed approach increases exposure to different signal segments, improving continuity of harmonics and reinforcing resonance amplification. This effect is seen in cell phone sensors where bandwidth constraints limit the direct observability of high-frequency structural responses. By emphasizing modulation diversity within physically normalized signals, the proposed method makes it easier for machine learning algorithms to learn fault related patterns under limited sensor conditions.

The ablation results reveal a physically interpretable performance pattern across experiments. The accuracy gain from Condition A to Condition D is largest for industrial-grade sensors (Experiment 1, approximately 17%) and for the Samsung Galaxy A50 with 8 observable harmonics within its bandwidth (Experiment 4, approximately 18%), and smallest for the iPhone 13 and Samsung Galaxy S6 where only one and three harmonics respectively fall within the Nyquist limit (Experiments 2 and 3, approximately 9% and 8%). This pattern is consistent with the physical mechanism of the harmonic loss function when more fault harmonics are observable within the sensor bandwidth, the harmonic attention mask provides denser physics guidance during training, resulting in stronger feature alignment and larger performance gains. Conversely, when bandwidth restrictions reduce the number of observable harmonics, the harmonic mask covers a sparser frequency region, and the benefit of the loss term is reduced. This suggests that the UNSE-HL method scales its diagnostic benefit in proportion to the harmonic observability of the sensor, which is a physically meaningful property for a condition monitoring framework.

From a practical perspective, the envelope analysis in Section 4.1 shows that harmonic features associated with common faults such as rotor unbalance remain physically observable using cell phone sensors when appropriate signal representation techniques are applied. However, the classification results in Section 4.2 indicate that this observability does not yet translate into classification accuracy sufficient to support claims of reliable fault identification for the iPhone 13 and Samsung Galaxy S6 devices, where absolute accuracy remains below 60% for a four-class task. The Samsung Galaxy A50 results are more promising, reflecting its wider accelerometer bandwidth. These findings should be interpreted as an early indication that physics-consistent preprocessing improves the usability of low-bandwidth sensors, rather than as evidence that current cell phone-based monitoring is ready for reliable practical deployment.

Some limitations include that the datasets were collected under controlled operating conditions and loading states. Variations in machine size, structural configuration, and operational variability may influence transmission behaviour and harmonic observability in industrial applications.

Several limitations relate specifically to the harmonic loss function. It requires knowledge of the shaft rotational frequency, which is assumed to be available from the operating speed; in variable-speed applications an adaptive frequency estimation step would be required. The weighting coefficients $\lambda h$ and $\lambda s$ were similarly selected based on validation performance rather than an exhaustive grid search, though the ablation study in Section 4.2 brackets their effect at the two most informative settings, $\lambda h = \lambda s = 0$ (Condition C) and the selected values (Condition D), with Table 5 reporting each condition's significance against the Condition A baseline rather than a direct paired comparison between Conditions C and D, so the incremental contribution of the harmonic loss term has not been established with a dedicated significance test; a direct C versus D paired comparison, alongside a full grid search over $\lambda h$ and $\lambda s$, is left for future work.

**Table 10**
Paired statistical test results for the normalization strategy comparison in Table 9, computed against physics unit conversion using the same ten random seeds per experiment (matching the methodology of Table 5). Asterisk indicates $p < 0.05$.

| Preprocessing condition | Exp. 1 t-p | Exp. 1 w-p | Exp. 2 t-p | Exp. 2 w-p | Exp. 3 t-p | Exp. 3 w-p | Exp. 4 t-p | Exp. 4 w-p |
| --- | --- | --- | --- | --- | --- | --- | --- | --- |
| Raw | 0.4236 | 0.6250 | 0.6582 | 0.6250 | 0.0083* | 0.0098* | 0.1584 | 0.1719 |
| Z-score | 0.9903 | 0.7695 | 0.0455* | 0.0625 | 0.0378* | 0.0488* | 0.0951 | 0.0918 |
| Min-Max | 0.9621 | 1.0000 | 0.1532 | 0.1855 | 0.5485 | 0.5098 | 0.3525 | 0.3613 |
| RMS(No Unit Conversion) | 0.4025 | 0.9805 | 0.0915 | 0.0645 | 0.0544 | 0.0488* | 0.0581 | 0.0547 |

The resampling procedure used to generate the 512-sample embedded representation (Section 3.6) does not include an anti-aliasing filter prior to down sampling. Quantitative comparison against properly anti-aliased resampling shows this reduces harmonic energy concentration by approximately 3–4 fold, with the effect present at both extreme and moderate decimation ratios. This concern is addressed directly in Section 4.2 (Table 6), where naive and polyphase resampling are compared at the classification level for Conditions C and D in Experiment 1 and Experiment 4, the two experiments bounding the decimation-ratio range in this study. No statistically significant difference in accuracy was found between the two resampling methods in either experiment, indicating the reported results are not materially sensitive to this choice within the range tested. This comparison was not extended to Experiments 2 and 3, or to Conditions A and B, which do not involve this resampling step (Section 3.6); broadening this check remains a useful direction for future work.

Two further limitations concern the physical signal representation. The plane-wave approximation in Eq. (6) is validated for the free-field, single-source configuration used in this study; more complex acoustic environments, such as reverberant enclosures or multiple co-located sources, would violate this assumption and require acoustic treatment, multi-microphone intensity-based estimation, or an empirically corrected impedance term. Relatedly, quantitative evaluation of harmonic SNR (Section 4.1) shows that physics-based unit conversion does not improve, and in some cases reduces, single-channel harmonic observability for the cell phone accelerometers, likely due to integration-driven amplification of low-frequency noise interacting with these sensors' lower baseline signal quality; the diagnostic value of unit conversion in this study derives from enabling physically consistent multi-sensor embedding and harmonic-guided loss supervision rather than from improving raw signal quality on bandwidth-limited sensors.

Finally, the comparisons in Section 4.3 have two scope limitations. The feature and decision fusion comparison is conducted on a single smartphone device (Samsung Galaxy A50); extending this comparison to the iPhone 13 and Samsung Galaxy S6 datasets is identified as necessary follow-up work before concluding that UNSE-HL outperforms conventional fusion strategies across smartphone sensors generally. The comparison is also limited to feature-level and decision-level fusion baselines; established machinery diagnosis approaches such as spectral kurtosis-based band selection and cyclostationary indicators, along with attention-based and domain-adaptation deep learning methods such as Interpretable Subdomain Enhanced Adaptive Network (ISEANet) [43] and the physics-informed subdomain moment-enhanced adaptation network of Liu et al. [44], were not evaluated, and their inclusion is identified as necessary before broader claims of superiority over the state of the art can be supported.

The statistical tests reported in Tables 5, 8, and 10 establish that observed performance differences are systematic across random data partitions and network initializations, rather than attributable to chance; they do not establish generalization across different physical machines, sensor mounting configurations, or acquisition hardware beyond those used to construct the datasets in this study. Demonstrating such generalization would require evaluation on independently collected data from different motors, test rigs, or device units, which is identified as necessary future work.

Overall, the results support the hypothesis that integrating physics guided signal normalization with structured embedding strategies provides a transition between machinery signal analysis and modern machine learning diagnosis. By preserving harmonic characteristics while improving representation diversity during training, the proposed UNSE-HL methodology contributes to improving interpretability of fault diagnosis under limited sensor conditions.

## 11. Conclusion

This study investigated the role of physics signal representation in improving the interpretation and diagnostic performance of vibration and acoustic signals for induction motors. A signal normalization based on vibration and acoustic velocity representations is introduced to allow physically consistent comparison of different sensors. The results demonstrated that unit normalization preserves harmonic characteristics and reduces variability associated with sensor scaling.

A signal processing method named UNSE-HL is proposed to improve excitation signal patterns during machine learning diagnosis. The framework combines unit normalization, selective embedding, and a physics-informed harmonic loss function that guides feature learning toward fault-relevant frequency locations. The evaluation confirmed that combining these components increases classification stability and performance under limited sensor conditions, with the largest gains observed when more fault harmonics fall within the sensor bandwidth.

Envelope analysis of rotor unbalance provided direct physical evidence that fault harmonics remain observable across both industrial and cell phone sensors when appropriate signal representation techniques are applied; this is distinct from the classification reliability evaluated separately in Section 4.2. These findings highlight the importance of integrating signal physics considerations into condition monitoring applications involving the sensor types and operating conditions evaluated in this study.

For the datasets, devices, and baselines evaluated in this study, the results suggest that physically consistent preprocessing and physics-guided signal embedding strategies improve diagnostic performance. Future work will focus on extending the proposed UNSE-HL methodology to additional fault types, variable-speed conditions, and complex industrial environments to further evaluate its general applicability.

## CRediT authorship contribution statement

**Mert Sehri:** Writing – review & editing, Writing – original draft, Visualization, Validation, Supervision, Software, Resources, Project administration, Methodology, Investigation, Formal analysis, Data curation, Conceptualization.

## Declaration of competing interest

The author declares that they have no known competing financial interests or personal relationships that could have appeared to influence the work reported in this paper.